\documentclass[10pt,twocolumn,letterpaper]{article}
\usepackage[pagenumbers]{cvpr}
\usepackage{graphicx,amsmath,amssymb,booktabs,multirow,needspace,tabularx}
\definecolor{cvprblue}{rgb}{0.21,0.49,0.74}
\usepackage{colortbl,tikz}
\newenvironment{ablationtable}{%
  \par\addvspace{4pt}\noindent\begin{minipage}{\columnwidth}%
  \captionsetup{type=table,font=small}\centering\footnotesize\renewcommand{\arraystretch}{0.95}
}{%
  \end{minipage}\par\addvspace{4pt}%
}
\definecolor{eaTableInk}{HTML}{184F50}
\definecolor{eaTableTint}{HTML}{E9F3F1}
\definecolor{eaTableRule}{HTML}{758886}
\newlength{\eaTableWidth}
\newcommand{\eaTableSetup}{%
  \centering\footnotesize
  \setlength{\eaTableWidth}{.95\linewidth}%
  \captionsetup{width=\eaTableWidth,font=small,labelfont=bf,justification=raggedright,singlelinecheck=false,skip=4pt}%
  \setlength{\tabcolsep}{1.9pt}%
  \setlength{\heavyrulewidth}{.65pt}%
  \setlength{\lightrulewidth}{.33pt}%
  \setlength{\cmidrulewidth}{.33pt}%
  \setlength{\aboverulesep}{.32ex}%
  \setlength{\belowrulesep}{.44ex}%
  \renewcommand{\arraystretch}{1.07}%
  \arrayrulecolor{eaTableRule}}
\newcommand{\eaBest}[1]{\textcolor{eaTableInk}{\textbf{#1}}}
\newcommand{\eaSecond}[1]{\underline{#1}}
\newcommand{\eaGain}[1]{\makebox[17pt][l]{\hspace{.13em}{\scriptsize\color{eaTableInk}#1}}}
\makeatletter
\newcommand{\eaBand}{\leavevmode\rlap{\color{eaTableTint}%
  \rule[-\dp\@arstrutbox]{\eaTableWidth}{\dimexpr\ht\@arstrutbox+\dp\@arstrutbox\relax}}}
\makeatother
\definecolor{eraseTeal}{HTML}{14858D}
\definecolor{eraseBlue}{HTML}{315DBC}
\newcommand{\eraseGradientTitle}{%
\textcolor{eraseTeal!100!eraseBlue}{E}%
\textcolor{eraseTeal!92!eraseBlue}{r}%
\textcolor{eraseTeal!83!eraseBlue}{a}%
\textcolor{eraseTeal!75!eraseBlue}{s}%
\textcolor{eraseTeal!67!eraseBlue}{e}%
\textcolor{eraseTeal!58!eraseBlue}{A}%
\textcolor{eraseTeal!50!eraseBlue}{n}%
\textcolor{eraseTeal!42!eraseBlue}{y}%
\textcolor{eraseTeal!33!eraseBlue}{t}%
\textcolor{eraseTeal!25!eraseBlue}{h}%
\textcolor{eraseTeal!17!eraseBlue}{i}%
\textcolor{eraseTeal!8!eraseBlue}{n}%
\textcolor{eraseTeal!0!eraseBlue}{g}}
\usepackage[breaklinks,colorlinks,allcolors=cvprblue]{hyperref}
\hypersetup{
  pdftitle={EraseAnything: A Unified Video Eraser for Objects and Overlays},
  pdfauthor={Deshui Miao, Yun Pei, Xingsen Huang, Haijun Zhang, Xin Li, Ming-Hsuan Yang}
}
\title{\texorpdfstring{%
  \raisebox{-3pt}[0pt][0pt]{\includegraphics[width=17pt]{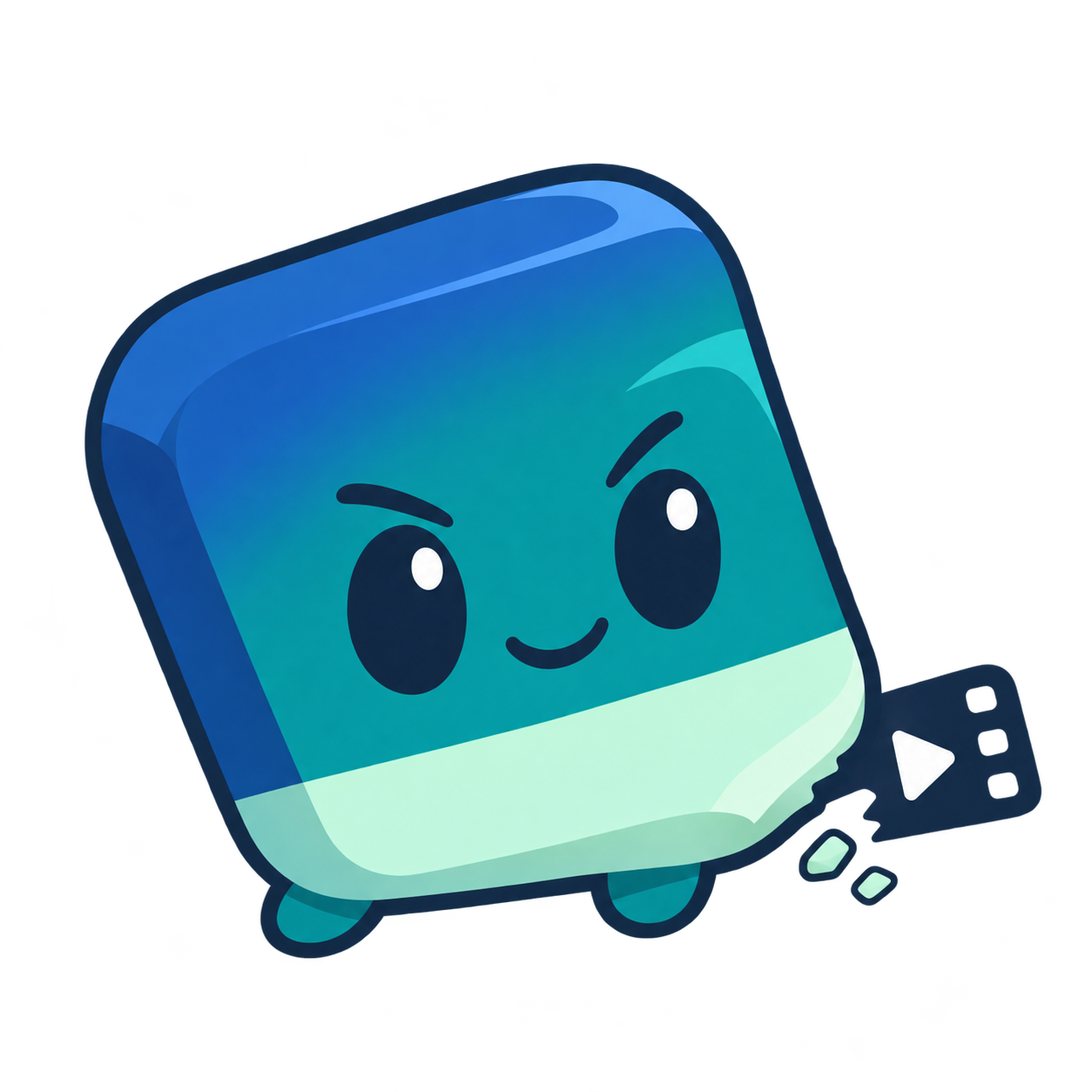}}\hspace{.18em}%
  \eraseGradientTitle: A Unified Video Eraser for Objects and Overlays
}{EraseAnything: A Unified Video Eraser for Objects and Overlays}}
\author{%
  Deshui Miao\textsuperscript{1}\quad
  Yun Pei\textsuperscript{2}\quad
  Xingsen Huang\textsuperscript{3}\quad
  Haijun Zhang\textsuperscript{1,*}\quad
  Xin Li\textsuperscript{4,*}\quad
  Ming-Hsuan Yang\textsuperscript{5}\\[3pt]
  {\small
  \textsuperscript{1}Harbin Institute of Technology, Shenzhen\qquad
  \textsuperscript{2}Sun Yat-sen University, Shenzhen Campus\qquad
  \textsuperscript{3}Hainan University}\\
  {\small
  \textsuperscript{4}Pengcheng Laboratory\qquad
  \textsuperscript{5}University of California, Merced\qquad
  \textsuperscript{*}Corresponding authors}%
}
\makeatletter
\let\erase@maketitle\@maketitle
\def\@maketitle{%
  \erase@maketitle
  \begin{minipage}{\textwidth}
    \centering
    \captionsetup{type=figure}
    \includegraphics[width=\textwidth]{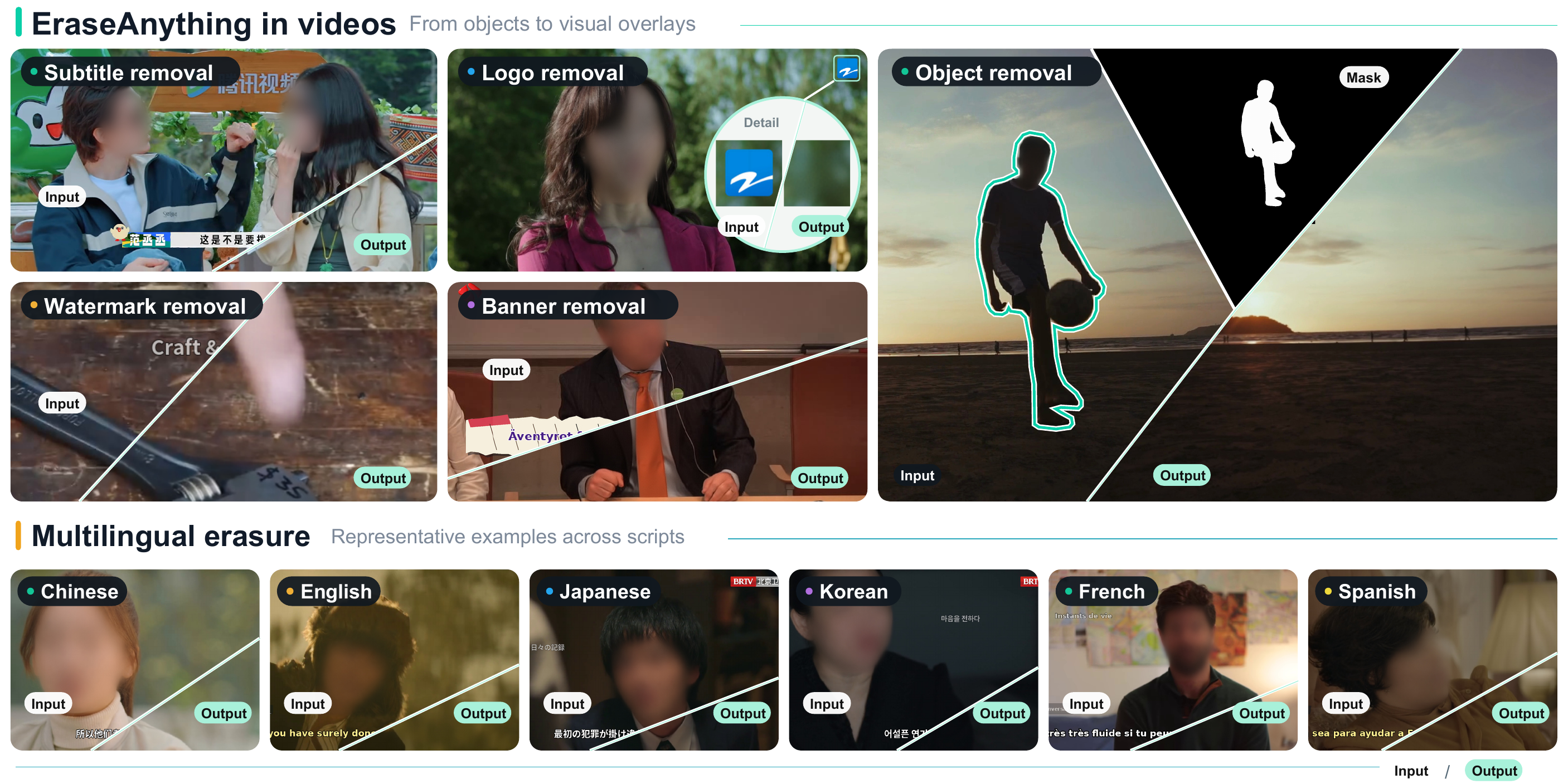}
    \caption{Inputs (left) and outputs (right) for object and overlay removal. Green marks the SAM~3~\cite{sam3} object mask, and the inset enlarges the logo. Faces are blurred in the figure. The subtitle clip comes from \href{https://youtu.be/P0njSUp1WGs?t=283}{Tencent Video, \emph{Natural High} S4}.}
    \label{fig:capabilities}
  \end{minipage}
}
\makeatother

\newcommand{\FullSequenceObjectAnalysis}{%
EraseAnything achieves the highest PSNR and SSIM on both benchmarks, exceeding the reported EffectErase PSNR by 2.15~dB on ROSE and 1.89~dB on VOR-Eval. EffectErase has the lowest LPIPS on both datasets and the lowest FVD on ROSE, whereas EraseAnything has the lowest FVD on VOR-Eval.%
}

\newcommand{\CompleteObjectResults}{%
Table~\ref{tab:regional_errors} reports regional MAE at $1024\times576$, separating the annotated object, changes outside the mask, and the remaining background.

\begin{table}[!tbp]
\begin{ablationtable}
\eaTableSetup
\caption{Regional MAE for full-sequence object removal, pooled over the pixels of each region and scaled by $10^2$. The outside region contains pixels that change between source and target beyond the object mask.}
\label{tab:regional_errors}
\begin{tabular*}{\eaTableWidth}{@{\extracolsep{\fill}}lrrr@{}}
\toprule
\textbf{Method} & Object $\downarrow$ & Outside $\downarrow$ & Background $\downarrow$ \\
\midrule
\multicolumn{4}{l}{\emph{ROSE}} \\
Unchanged source & 22.76 & 12.99 & 0.78 \\
\eaBand\textbf{EraseAnything} & 3.65 & 2.86 & 1.17 \\
\midrule
\multicolumn{4}{l}{\emph{VOR-Eval}} \\
Unchanged source & 29.50 & 10.32 & 1.89 \\
\eaBand\textbf{EraseAnything} & 6.78 & 6.61 & 2.17 \\
\bottomrule
\end{tabular*}
\end{ablationtable}
\end{table}

Outside the mask, EraseAnything reduces MAE on changed pixels from 12.99 to 2.86 on ROSE and from 10.32 to 6.61 on VOR-Eval. On the remaining background, MAE rises from 0.78 to 1.17 and from 1.89 to 2.17, respectively. Both changes are larger on ROSE. A single score over all pixels outside the mask would merge these opposing effects.
}

\newcommand{\IdentityResults}{%
\subsubsection{How much does the model change a clean video?}
\label{sec:identity-controls}
We apply the overlay instruction with a zero mask to 24 clean clips from distinct source groups (11 short and 13 long). Every pixel should remain unchanged, so any reconstruction error measures an unintended edit. This control tests whether the instruction alone triggers a change when the requested overlay is absent. Table~\ref{tab:identity_controls} reports a Keep MAE of $0.87\times10^{-2}$ and a Full PSNR of 37.29~dB.

\begin{table}[!tbp]
\begin{ablationtable}
\eaTableSetup
\caption{Preservation on 24 identity controls. PSNR is in dB, while MAE, LPIPS, and TDE are scaled by $10^2$.}
\label{tab:identity_controls}
\begin{tabular*}{\eaTableWidth}{@{\extracolsep{\fill}}lrrrr@{}}
\toprule
\textbf{Method} & \shortstack{Keep\\MAE $\downarrow$} & \shortstack{Full\\PSNR $\uparrow$} & \shortstack{Full\\LPIPS $\downarrow$} & \shortstack{Full\\TDE $\downarrow$} \\
\midrule
\eaBand\textbf{EraseAnything} & 0.87 & 37.29 & 1.38 & 1.44 \\
\bottomrule
\end{tabular*}
\end{ablationtable}
\end{table}
}

\newcommand{\InferenceBudgetResults}{%
\subsubsection{How many inference calls are needed?}
Table~\ref{tab:ablation_steps} varies the inference budget while fixing the weights, conditioning, noise seeds, schedule endpoints, and windowing. Increasing the budget from two calls to four adds 1.29~dB in Edit PSNR, whereas a further increase to eight adds only about 0.25~dB and raises latency from 9.4 to 18.6 seconds per clip. Four calls thus capture most of the measured gain in this range. Figure~\ref{fig:four_step_sampling} traces one four-call run for each task.

\begin{ablationtable}
\eaTableSetup
\caption{Inference calls on 60 short mixed clips. LPIPS and MAE are scaled by $10^{2}$.}
\label{tab:ablation_steps}
\begin{tabular*}{\eaTableWidth}{@{\extracolsep{\fill}}lrrrr@{}}
\toprule
\textbf{Calls} & Edit PSNR $\uparrow$ & Edit LPIPS $\downarrow$ & Keep MAE $\downarrow$ & s/clip $\downarrow$ \\
\midrule
1 & 25.80 & 0.95 & 0.88 & 2.50 \\
2 & 28.91 & 0.52 & 0.77 & 4.80 \\
\eaBand\textbf{4} & 30.20 & 0.33 & 0.73 & 9.40 \\
8 & 30.45 & 0.31 & 0.73 & 18.60 \\
\bottomrule
\end{tabular*}
\end{ablationtable}

\begin{figure*}[tbp]
\centering
\includegraphics[width=.96\linewidth]{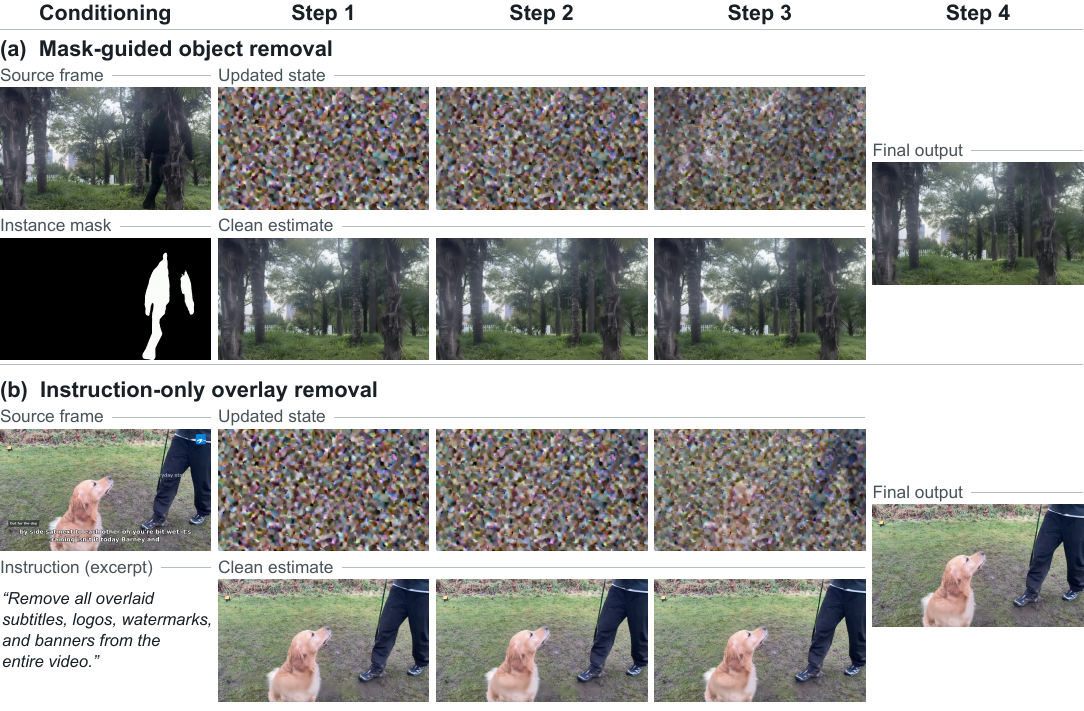}
\caption{\textbf{Four-step sampling for object and overlay removal.} Both examples follow frame 109 (zero-based), with the upper row decoding the Euler states at noise levels $0.938$, $0.834$, $0.628$, and $0$, and the lower row decoding the corresponding clean estimate after each call. The estimates reveal grass behind the person and scene detail beneath the subtitles while the corresponding states still contain noise. At step~4 the updated state and clean estimate coincide.}
\label{fig:four_step_sampling}
\end{figure*}
}

\newcommand{\JointTrainingResults}{%
\subsubsection{How does joint training affect each task?}
We match the initialization, optimizer, update count, global batch size, and resolution buckets across runs. Because the joint run splits its samples evenly between the two task families, each receives half the training exposure of its specialist. Relative to the specialists, joint training reduces PSNR by 0.24~dB on ROSE, 0.19~dB on VOR-Eval, and 0.41~dB in the edit region of the overlay subset. Training the shared model costs 286 GPU-hours, compared with 316 GPU-hours in total for the two specialists (Table~\ref{tab:ablation_joint}).

\begin{ablationtable}
\eaTableSetup
\caption{Task-specific and joint training. Keep MAE is scaled by $10^{2}$. n/a: task not trained.}
\label{tab:ablation_joint}
\begin{tabular*}{\eaTableWidth}{@{\extracolsep{\fill}}lrrrrr@{}}
\toprule
 & \multicolumn{2}{c}{\textbf{Object PSNR $\uparrow$}} & \multicolumn{2}{c}{\textbf{Overlay (60 cases)}} & \shortstack{Train\\GPU-h} \\
\cmidrule(lr){2-3}\cmidrule(lr){4-5}
\textbf{Training} & ROSE & VOR & \shortstack{Edit\\PSNR $\uparrow$} & \shortstack{Keep\\MAE $\downarrow$} & \\
\midrule
Object-only & 34.55 & 25.58 & n/a & n/a & 164 \\
Overlay-only & n/a & n/a & 30.61 & 0.69 & 152 \\
\eaBand\textbf{Joint} & 34.31 & 25.39 & 30.20 & 0.73 & 286 \\
\bottomrule
\end{tabular*}
\end{ablationtable}
}

\newcommand{\ModelCostResults}{%
\subsubsection{Where does computation increase?}
At fixed batch size, precision, and sharding, differentiating through the four-call rollout increases training memory and iteration time. Both additive models take 8.9 seconds per clip at inference, whereas asymmetric streams add 0.5 seconds per clip (Table~\ref{tab:ablation_cost}).

\begin{ablationtable}
\eaTableSetup
\caption{Training and inference cost per 41-frame $1024\times576$ clip.}
\label{tab:ablation_cost}
\begin{tabular*}{\eaTableWidth}{@{\extracolsep{\fill}}lrrr@{}}
\toprule
\textbf{Variant} & \shortstack{Train mem.\\(GB)} & \shortstack{Train\\s/iter} & \shortstack{Infer.\\s/clip} \\
\midrule
Flow matching, additive & 44 & 3.20 & 8.90 \\
Full rollout, additive & 61 & 9.40 & 8.90 \\
\eaBand\textbf{Full rollout, asym.\ streams} & 65 & 10.10 & 9.40 \\
\bottomrule
\end{tabular*}
\end{ablationtable}
}

\newcommand{\RealVideoDiagnostics}{%
\needspace{14\baselineskip}
\subsubsection{Failure modes on real videos}
We process up to ten seconds from each of 89 unpaired videos with an overlay instruction and a zero mask (23,991 frames). Inspecting the first, middle, and last frames of 36 videos reveals two types of errors.

\noindent\textbf{Scene text versus added text.}
The model removes a red electronic sign whose high-contrast lettering resembles a subtitle, even though the sign belongs to the scene.

\noindent\textbf{Large decorative overlays.}
On an opening poster, parts of a decorative title remain visible where the graphic covers much of the frame.
}

\begin{document}
\maketitle
\raggedbottom
\setcounter{dbltopnumber}{3}
\renewcommand{\dbltopfraction}{.96}
\renewcommand{\topfraction}{.94}
\renewcommand{\textfraction}{.045}
\renewcommand{\dblfloatpagefraction}{.68}
\setlength{\dbltextfloatsep}{10pt plus 2pt minus 2pt}
\setlength{\dblfloatsep}{7pt plus 2pt minus 1pt}
\begin{abstract}
Removing a selected object can also require removing its shadow or reflection outside the mask, whereas an instruction to erase an overlay may leave its location entirely unspecified. We present EraseAnything, which conditions full-frame reconstruction on spatial or semantic selection and learns complete edits from incomplete cues using paired clean videos. Source--clean differences strengthen supervision for associated changes beyond the selected object, while a training-only occupancy head teaches generator features to localize targets without spatial input. Separate source, selection, and reconstruction token streams interact through asymmetric attention, allowing reconstruction to read scene evidence while keeping conditioning features independent of the noisy state. We jointly train the generator for both tasks through the four Euler updates used at inference. Because these updates remain connected, the final reconstruction loss reaches earlier predictions through later states, while intermediate clean estimates and latent-frame differences supervise appearance and motion. We further construct EraseKeep-Bench, comprising 1,200 paired variants of 200 backgrounds across six tasks and nine languages, with exact overlay supports and identity controls to measure erasure and preservation separately. Among the methods compared, EraseAnything achieves the highest PSNR on ROSE and VOR-Eval and leads all ten metrics on mixed overlays in EraseKeep-Bench.
\end{abstract}
\par\noindent{\small\urlstyle{same}\textbf{Project page:}~\url{https://yahooo-m.github.io/EraseAnything/}}\par
\begin{figure*}[!t]
  \centering
  \includegraphics[width=\textwidth]{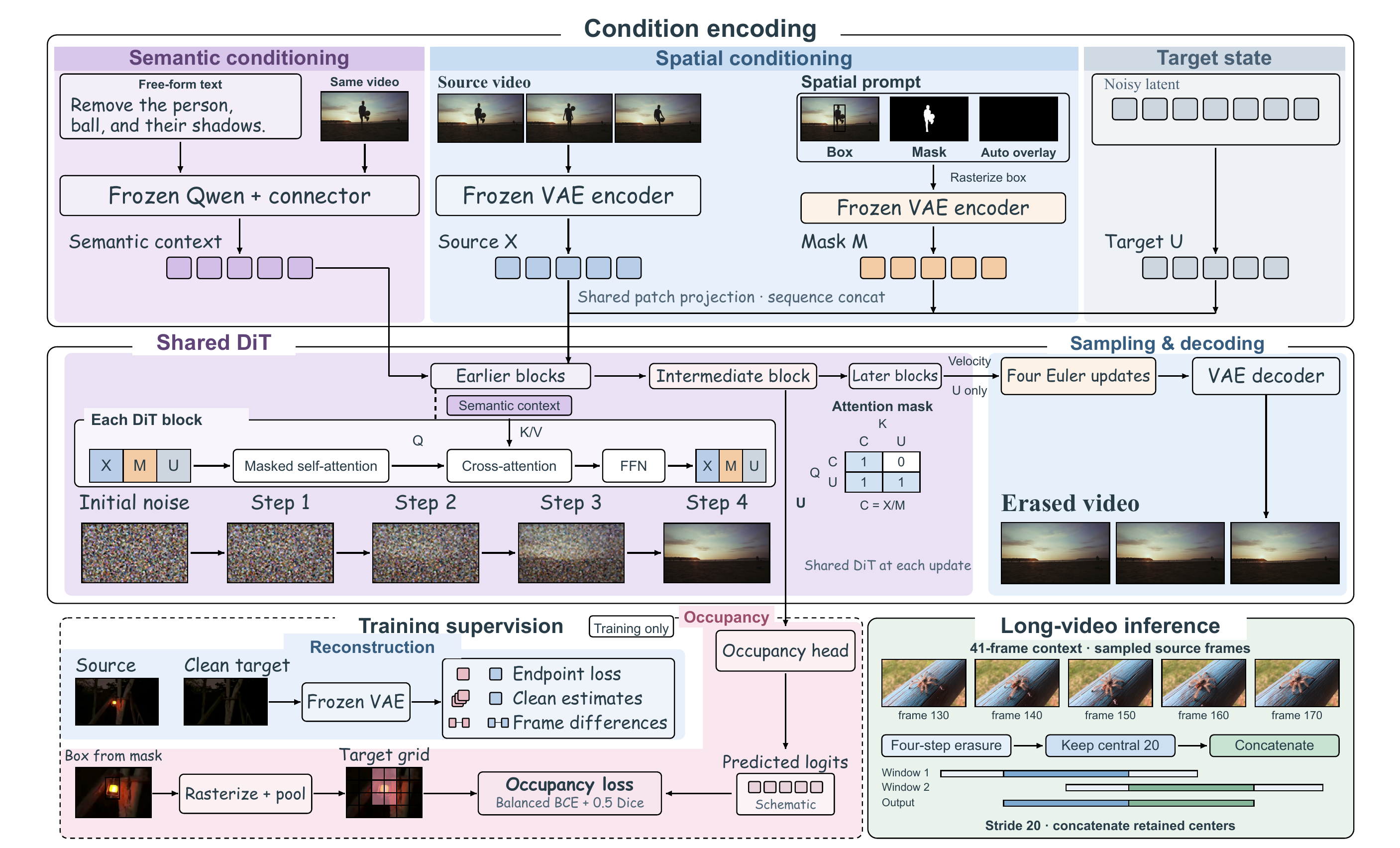}
  \caption{\textbf{Overview of EraseAnything.} Condition encoding (top) supplies spatial and semantic features to a shared DiT (middle) for four-step reconstruction with asymmetric attention. Reconstruction and occupancy supervision (bottom left) teach complete erasure and localization. For long videos (bottom right), we show selected frames from each 41-frame window and concatenate the central 20 predictions per window.}
  \label{fig:overview}
\end{figure*}
\needspace{4\baselineskip}
\section{Introduction}
\label{sec:introduction}

Video erasure must reconstruct a scene after removing selected content and its associated effects. Removing a person may require changing a reflection outside the person's silhouette, whereas removing subtitles should preserve text that belongs to the scene. In both cases, the user's selection leaves part of the desired transformation unspecified: an object mask can omit related effects, and an instruction to remove overlays gives no explicit target locations. The shared challenge is to infer the complete edit from a cue that specifies \emph{what to erase} while preserving unrelated content over time (Fig.~\ref{fig:capabilities}).

Existing approaches differ in how the user identifies the target. Mask-guided video inpainting reconstructs a designated region~\cite{diffueraser}, whereas ROSE~\cite{rose} and EffectErase~\cite{effecterase} also remove effects that extend beyond an object's mask. CLEAR~\cite{clear} and SEDiT~\cite{sedit} locate subtitles from the video itself, while the concurrent DeOverlay~\cite{deoverlay} handles diverse overlays with box guidance. An object mask, an enclosing box, and an overlay instruction supply different amounts of spatial information, yet each asks for a complete clean scene. This common reconstruction goal motivates a model that can use the available cue without treating its extent as the boundary of the output edit.

In EraseAnything, \emph{the cue selects the target, while the paired clean video shows where the scene must change}. Differences between the source and clean video give reconstruction errors on associated effects greater weight, even when those effects fall outside the selection. When the instruction supplies no location, a training-only occupancy head teaches intermediate generator features to locate the target. To keep the surrounding scene available as evidence throughout generation, asymmetric attention lets reconstruction tokens read the source and selection streams while keeping both conditioning streams independent of the noisy reconstruction (Fig.~\ref{fig:overview}).

Because an early reconstruction error changes the input to every subsequent call, training at an isolated noise level cannot directly penalize its effect on the completed video. Following differentiable sampling optimization~\cite{e2ed,npedit}, we unroll all four Euler updates used at inference so that the endpoint loss reaches the early predictions through the states they produce. Intermediate clean estimates and latent-frame differences add direct supervision for appearance and temporal changes along the same trajectory.

A full-frame score can hide a small residual overlay, while scoring the entire input box mixes its reconstruction with preservation of the surrounding background. To measure these outcomes separately, \emph{EraseKeep-Bench} records the exact support of each composited overlay and scores reconstruction inside that support and preservation outside it. Its 1,200 paired variants use 200 backgrounds across nine languages. Each background appears with subtitles, logos, watermarks, banners, and their mixture, so that overlay type varies while scene content stays fixed. Each background also provides an unchanged control. We evaluate 24 of these controls to measure unintended edits.

For object removal, EraseAnything exceeds the reported PSNR of EffectErase by 2.15~dB on ROSE and 1.89~dB on VOR-Eval (Table~\ref{tab:local_reconstruction}). Without spatial input, EraseAnything leads all ten metrics on the 200 mixed-overlay cases of EraseKeep-Bench, reaching 29.92~dB Edit PSNR, 3.74~dB above box-guided ProPainter (Table~\ref{tab:overlay_results}). Our contributions are as follows.
\begin{itemize}
    \item We introduce EraseAnything, a shared full-frame generator that separates target selection from edit support so it can learn both mask-guided object removal and instruction-only overlay removal from incomplete cues.
    \item We train the model to locate selected targets through occupancy supervision and to recover associated effects through paired-change weighting, while asymmetric conditioning supplies source evidence throughout the four-call reconstruction trained end to end.
    \item We construct EraseKeep-Bench, whose exact edit supports and identity controls separate erasure quality from unintended scene changes and reveal how accurately reconstructed regions evolve over time.
\end{itemize}

\section{Related work}
\label{sec:related}

We review recent work from three perspectives: object removal, overlay localization, and few-step editing.

\noindent\textbf{Object removal and associated effects.} Object removal can require changing shadows, reflections, and illumination beyond the input mask. DiffuEraser~\cite{diffueraser} combines diffusion with propagation priors and expanded temporal context for masked video completion. ROSE~\cite{rose} studies object-associated effects with synthetic paired videos, retains the complete source video as a reference, and predicts a source--target difference mask through an auxiliary head. During training, it augments masks with points, boxes, dilation, and erosion. EffectErase~\cite{effecterase} introduces the VOR dataset and jointly learns object removal and insertion, using task-aware region guidance and consistency between their affected-region estimates. Here, annotation occupancy supervises target localization, while paired differences weight full-frame reconstruction across objects, associated effects, and background.

\noindent\textbf{Overlay removal and localization.} Automatic overlay removal must locate a requested category without explicit spatial input. CLEAR~\cite{clear} learns subtitle priors from paired pixel differences with disentangled encoders for mask-free inference. SEDiT~\cite{sedit} concatenates source and noisy video tokens for single-step, mask-free subtitle removal and carries a clean frame between chunks. The concurrent work DeOverlay~\cite{deoverlay} introduces DVTE-Bench and source-initialized flow with local visibility-normalized aggregation, global source context, and additive mask embeddings for diverse text overlays. Its main evaluation uses bounding-box conditioning and source paste-back. We use spatial cues as conditions for full-frame reconstruction and jointly learn instance-selected object removal and instruction-selected overlay removal.

\noindent\textbf{Few-step editing and differentiable rollouts.} Kiwi-Edit~\cite{kiwi} uses flow matching~\cite{flowmatching} to learn a velocity field at intermediate noise levels, conditioning video editing on a multimodal semantic encoder and additive source features. EraseAnything retains its semantic pathway and frozen VAE while representing the source, mask, and target as separate token streams. MiniMax-Remover~\cite{minimax} distills curated removal outputs with minimax noise optimization, while SEDiT and CLEAR also explore few-step removal. E2ED$^{2}$~\cite{e2ed} optimizes final latent reconstruction through a short sampling chain, and NP-Edit~\cite{npedit} unrolls image editing with differentiable vision--language feedback and distribution matching. For paired video erasure, training differentiates through the same four Euler updates used at inference, with supervision on the endpoint, intermediate clean estimates, and temporal differences. Table~\ref{tab:ablation_rollout} compares flow matching, detached rollouts, and full differentiation under four-call inference.
\section{Method}
\label{sec:method}

EraseAnything learns both mask-guided object removal and instruction-only overlay removal by reconstructing the full frame against a paired clean video. Target occupancy supervises localization when an instruction omits the target's position, while asymmetric attention keeps the source available as stable evidence as the generator refines the reconstruction over four calls (Fig.~\ref{fig:overview}).

\subsection{Target selection and complete reconstruction}
\label{sec:formulation}

Let $x$ be a source video, $p$ an erasure instruction, and $M_{\mathrm{in}}$ a spatial selection. We predict $\hat y=G_\theta^{(4)}(x,p,M_{\mathrm{in}})$ using four calls to a shared DiT and a frozen VAE decoder. An object mask identifies an instance, and a supplied box is rasterized into the same mask interface. For automatic overlay removal, $M_{\mathrm{in}}=0$ and the instruction identifies the requested category. In each case the cue conditions reconstruction across the full frame, allowing the decoder to change pixels beyond the selection wherever the clean target requires it.

An aligned clean video $y$ supplies the full training target because its difference from $x$ captures both the selected content and any associated appearance changes. Thus $M_{\mathrm{in}}$ helps identify the target, whereas the pair $(x,y)$ teaches which parts of the frame to reconstruct or preserve. We write $z^\star$ for the VAE encoding of $y$, $z_0$ for Gaussian target noise, and $z_4$ for the edited latent after four updates. The decoder produces $\hat y$ from $z_4$.

\subsection{Recovering changes beyond the cue}
\label{sec:complete-edit}

An object mask can identify the target precisely yet leave its reflection or shadow outside the selected region. To include these effects, we supervise all of $z_4$ against $z^\star$, giving additional weight to the selected target and to changes revealed by the paired clean video. The endpoint loss is $\mathcal{L}_{\mathrm{end}}=\rho_W(z_4,z^\star)$, where $\rho_W$ is spatially weighted Smooth L1. For each video, we divide the weighted sum by the summed weights and latent channel count, then average over the batch.

Annotated targets receive weight $3$, source--clean difference regions receive weight $2$, and the remaining background receives weight $1$, with the larger weight taking precedence wherever regions overlap. We threshold the maximum absolute RGB-channel difference between $x$ and $y$ in $[0,1]$ at $0.05$, then pool this difference map and the target annotation to the VAE grid. A changed region outside the object annotation therefore receives extra reconstruction weight, while the remaining pixels still contribute to the loss. For overlays, the same weighting scheme uses spatial annotations during training even though the input mask remains zero.

\subsection{Learning localization from the cue}
\label{sec:occupancy}

An instruction such as ``remove overlays'' identifies a category but leaves its locations to the model. We encode the video and instruction with the frozen Qwen2.5-VL-3B~\cite{qwen25vl} interface inherited from Kiwi-Edit~\cite{kiwi}. A frozen MLP maps the states of 512 appended queries to semantic tokens $C_{\mathrm{sem}}$, while the encoder and queries also remain fixed. A frozen VAE separately encodes the source video and the RGB-replicated input mask. A shared patch projection with separate type embeddings converts the source, mask, and current target latent into token streams $X$, $M$, and $U$. The semantic tokens supply video-conditioned removal intent even when $M_{\mathrm{in}}=0$.

Because a small overlay occupies few tokens among many background tokens, the reconstruction features must localize the overlay as well as recover the scene beneath it. An occupancy head attached to $U$ after the 12th DiT block gives these features a direct localization objective. Its labels are separate from the input selection: an automatic overlay pair provides spatial training labels while retaining a zero input mask. The binary annotation map $A$ comes directly from a dense mask or, when only boxes are available, from the rasterized union of the valid boxes in each frame. We align $A$ with the causal VAE time grid, treating the first frame separately and grouping subsequent frames in fours, then spatially max-pool it onto the DiT patch grid. For the pixels and frames $\Omega_q$ assigned to token $q$, the label is
\begin{equation}
  o_q = \max_{(t,h,w)\in\Omega_q} A_{t,h,w}.
  \label{eq:occupancy-target}
\end{equation}
Max pooling retains a small target whenever it occupies any part of a token's support.

The head applies layer normalization, a linear layer, GELU, and a second linear layer to produce one occupancy logit per target token. Balanced binary cross-entropy averages positive and negative cells separately, while a Dice term with coefficient $0.5$ measures overlap using the sigmoid probabilities. The resulting loss $\mathcal{L}_{\mathrm{occ}}$ sends localization gradients into the shared generation features during training. At inference, the generator uses those features to predict a full-frame velocity after the auxiliary head is removed.

\subsection{Preserving the scene during reconstruction}
\label{sec:conditioning}

The source provides a stable scene reference as the target stream evolves from noise to an edited video. After concatenating $X$, $M$, and $U$ along the sequence dimension, we allow source and mask tokens to attend only to these two conditioning streams, whereas target tokens can attend to all three. At each layer, reconstruction tokens can thus read the scene and selection while the conditioning features remain independent of the noisy target.

Attention permissions depend on stream identity rather than spatial location. A target token beyond the selection can therefore read the scene and cue to reconstruct associated effects, while the paired clean video teaches it to preserve content elsewhere.

All segments use 3D rotary position encoding, with timestep zero for the source and mask tokens and the current noise timestep for the target tokens. Each DiT block applies masked self-attention, cross-attention, and a feed-forward network. In cross-attention, the hidden tokens supply the queries, while $C_{\mathrm{sem}}$ supplies the keys and values. Only target tokens contribute to the velocity readout. Although the encodings $\mathcal C=(X,M,C_{\mathrm{sem}})$ stay fixed across calls, the shared DiT recomputes their hidden features at each target state.

\noindent\textbf{Optimizing the delivered four-call result.} \label{sec:rollout} Preservation and erasure are supervised together against the clean target. To apply that objective to the reconstruction obtained with four calls, we retain the sampling computation during training. The inherited shifted Euler schedule~\cite{kiwi} uses four updates on noise levels $\sigma_0>\sigma_1>\sigma_2>\sigma_3>\sigma_4=0$:
\begin{equation}
  \begin{aligned}
    v_j &= v_\theta(z_j,\sigma_j;\mathcal C),\\
    z_{j+1} &= z_j+(\sigma_{j+1}-\sigma_j)v_j,
    \qquad j=0,1,2,3.
  \end{aligned}
  \label{eq:rollout}
\end{equation}
Following end-to-end sampling optimization~\cite{e2ed}, we backpropagate the endpoint loss through all four updates without detaching their states, so an early prediction receives gradients for its effect on later velocities and the final reconstruction. All calls share the same parameters, and the source latent remains a condition separate from the Gaussian target initialization.

\noindent\textbf{Appearance and temporal supervision.} Intermediate clean estimates give the first three calls direct appearance supervision: $\mathcal L_{\mathrm{clean}}$ averages $\rho_W(z_j-\sigma_jv_j,z^\star)$ over $j=0,1,2$. Each estimate extrapolates to zero noise for supervision, while the Euler state supplies the input to the next call. The temporal term $\mathcal L_{\mathrm{temp}}$ compares adjacent latent-frame differences of $z_4$ and $z^\star$ with Smooth L1, using the maximum weight at the two frames. Matching target differences preserves the clean video's temporal changes as well as its appearance. The full objective is
\begin{equation}
  \begin{aligned}
  \mathcal L_{\mathrm{rec}}&=\mathcal L_{\mathrm{end}}
    +0.05\mathcal L_{\mathrm{clean}}+0.2\mathcal L_{\mathrm{temp}},\\
  \mathcal L&=\mathcal L_{\mathrm{rec}}+\lambda_{\mathrm{occ}}\mathcal L_{\mathrm{occ}},\quad \lambda_{\mathrm{occ}}=0.1.
  \end{aligned}
  \label{eq:reconstruction}
\end{equation}
Table~\ref{tab:ablation_rollout} measures the reconstruction and temporal benefit of optimizing this executed four-call trajectory. Figure~\ref{fig:four_step_sampling} shows the updated states and clean estimates for both tasks.

\subsection{Joint training and inference}
\label{sec:joint}

To train one generator for both tasks, we sample ROSE training pairs, VOR training pairs, and overlay pairs with probabilities of 25\%, 25\%, and 50\%. The 176,362 pairs comprise 16,663 ROSE, 57,735 VOR, and 101,964 overlay examples. The overlay corpus combines 81,964 OCR-screened pairs and 20,000 additional text-overlay pairs, with clean identity inputs and online logo augmentation. Object examples supply an instance mask and a fixed removal instruction, whereas overlay examples supply a zero mask and an overlay-removal instruction. Their masks or boxes supervise reconstruction weights and occupancy. Both tasks use the same reconstruction and occupancy objectives. Gradient checkpointing and fully sharded data parallelism support differentiation through four calls, with one 41-frame training clip per device.

\noindent\textbf{Video inference.} \label{sec:long-video} Both short and long videos use overlapping 41-frame source windows. Each window executes four updates and contributes its central 20 decoded frames at a stride of 20, using the surrounding source frames as temporal context. Clamping out-of-range source indices and retaining only the remaining frames from the final block preserves the frame count and temporal order when the centers are joined. Appendix~\ref{sec:overlay_inference_details} gives the exact indexing and noise-seed rule.

\section{EraseKeep-Bench}
\label{sec:benchmark}

\begin{figure*}[!t]
\centering
\includegraphics[width=\textwidth]{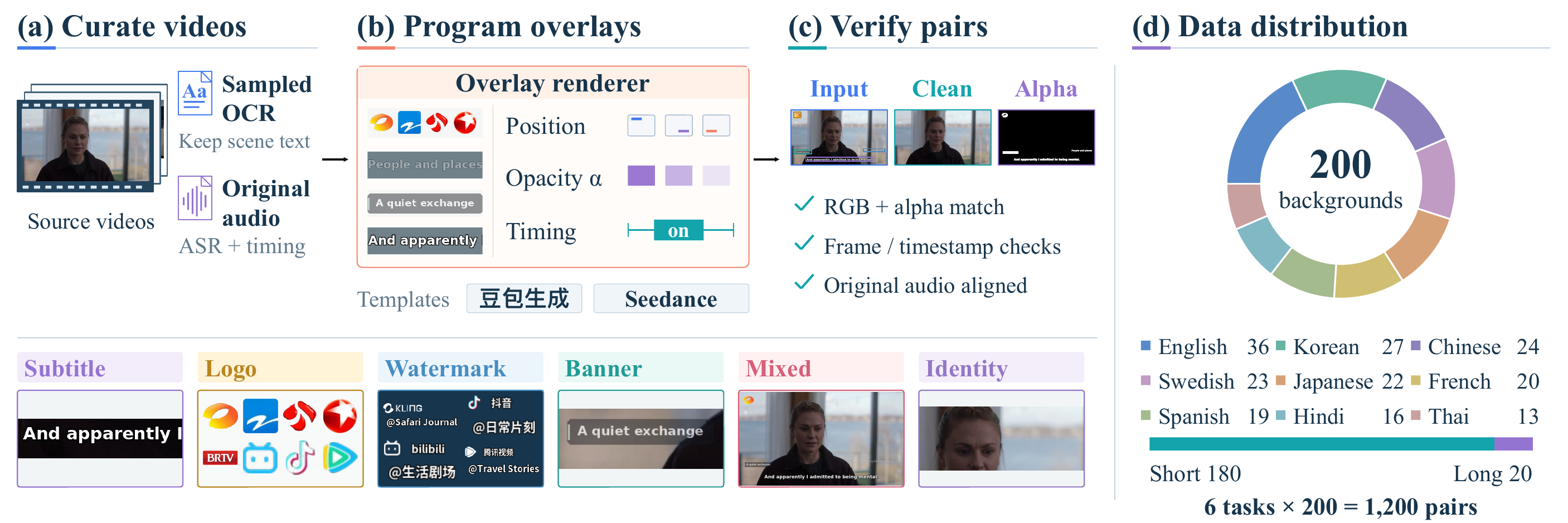}
\caption{EraseKeep-Bench construction and distribution. Each OCR-screened background yields six paired variants with exact edit supports. Right: spoken-language and short/long counts over 200 backgrounds.}
\label{fig:benchmark_construction}
\end{figure*}

Full-frame erasure must recover covered content and preserve the uncovered scene. We build \emph{EraseKeep-Bench} to evaluate these two outcomes with independently recorded edit support (Fig.~\ref{fig:benchmark_construction}). It contains 200 backgrounds from 178 source groups: 180 short clips of 8--20~s and 20 long clips of 105--389~s, totaling 118.7 minutes. Six paired variants per background yield 1,200 cases across nine spoken languages.

\noindent\textbf{Construction.} We select intervals from project footage, OpenHumanVid~\cite{openhumanvid}, LVOmniBench~\cite{lvomnibench}, and Wikimedia Commons, screen them for existing overlays with sampled OCR and contact sheets, and freeze the frames and audio so that clean targets come directly from the source scene. Whisper large-v3~\cite{whisper} supplies word-timed subtitles in the original language, rendered with language-appropriate fonts. We record per-frame RGBA positions and opacity for watermarks, logos, banners, and subtitles and composite them in that order. Each background yields four single-overlay variants, their mixture, and an unchanged identity control, all sharing one clean target.

\noindent\textbf{Exact supports.} Positive effective alpha defines the edit support, including outlines and fades, and its complement is the preservation region. For every case, we verify pixel equality outside the support, decoded RGB and audio, frame counts, and timestamps. Automatic erasers receive frames and an instruction, while assisted methods also receive annotation-derived boxes. Across methods, the clean targets and exact supports define the scoring regions. Identity controls contain no added layer, so the entire frame is a preservation region.

\noindent\textbf{Evaluation metrics.} \emph{Edit} evaluates reconstruction within the exact overlay support, \emph{Keep} evaluates preservation on its complement, and \emph{Full} evaluates the whole frame. PSNR measures pixel reconstruction accuracy, SSIM local structural similarity, and AlexNet LPIPS perceptual difference. Keep MAE measures absolute RGB error outside overlays. Temporal difference error (TDE) compares predicted frame-to-frame changes with those of the clean target at the same pixel locations. Edit LPIPS replaces predictions outside the overlay support with the clean target before perceptual comparison. We compute clip scores, average within each source group, and weight groups equally. Appendix~\ref{sec:supp_overlay_metrics} specifies formulas, frame sampling, and perceptual preprocessing.

\section{Experiments}
\label{sec:experiments}

\subsection{Experimental setup}
For both object and overlay removal, the shared model uses AdamW~\cite{adamw}, BF16, and frozen encoders during training (Sec.~\ref{sec:joint}). At inference, four updates reconstruct each 41-frame window, of which 20 frames are retained for the output. Appendix~\ref{sec:protocol_details} gives additional settings.

\subsection{Object removal on public benchmarks}
\FullSequenceObjectAnalysis

\begin{table*}[!t]
\eaTableSetup
\caption{Object removal on ROSE and VOR-Eval. We score unmarked rows over 90 and 240 frames per video, respectively, at $832\times480$. $\dagger$ and $\ddagger$ denote published results from EffectErase~\cite{effecterase} (Table~2) and SVOR~\cite{svor} (Table~6), respectively. PSNR and its gains over EffectErase are in dB, while SSIM and LPIPS are scaled by $10^2$. Dashes indicate unreported values.}
\label{tab:local_reconstruction}\label{tab:supp_fullseq}
\begin{tabular*}{\eaTableWidth}{@{\extracolsep{\fill}}lrrrr@{\hspace{8pt}}rrrr@{}}
\toprule
 & \multicolumn{4}{c}{\textbf{ROSE}} & \multicolumn{4}{c}{\textbf{VOR-Eval}} \\
\cmidrule(lr){2-5}\cmidrule(l){6-9}
\textbf{Method} & \multicolumn{1}{c}{PSNR $\uparrow$} & SSIM $\uparrow$ & LPIPS $\downarrow$ & FVD $\downarrow$ & \multicolumn{1}{c}{PSNR $\uparrow$} & SSIM $\uparrow$ & LPIPS $\downarrow$ & FVD $\downarrow$ \\
\midrule
VACE (1.3B) & 20.79\eaGain{} & 73.25 & 16.42 & 246.62 & 17.76\eaGain{} & 58.10 & 30.24 & 712.58 \\
MiniMax & 26.92\eaGain{} & 91.28 & 10.28 & 143.98 & 21.50\eaGain{} & 77.45 & 25.69 & 470.18 \\
ProPainter$^{\dagger}$ & 27.20\eaGain{} & 91.50 & 9.50 & 171.02 & 21.98\eaGain{} & 80.00 & 22.50 & 589.01 \\
OmniPaint$^{\dagger}$ & 27.57\eaGain{} & 91.00 & 8.50 & 809.65 & 21.51\eaGain{} & 78.10 & 20.10 & 1439.87 \\
DiffuEraser & 27.60\eaGain{} & 92.09 & 9.33 & 166.50 & 21.70\eaGain{} & 78.85 & 24.08 & 499.86 \\
ObjectClear$^{\dagger}$ & 29.54\eaGain{} & 92.00 & 7.60 & 742.83 & 22.58\eaGain{} & 78.70 & \eaSecond{19.00} & 1391.86 \\
ROSE$^{\dagger}$ & 31.12\eaGain{} & 91.70 & 7.70 & \eaSecond{72.18} & 22.97\eaGain{} & 79.20 & 20.30 & 383.08 \\
SVOR$^{\ddagger}$ & 31.47\eaGain{} & 93.35 & \eaSecond{4.51} & -- & --\eaGain{} & -- & -- & -- \\
EffectErase$^{\dagger}$ & \eaSecond{32.16}\eaGain{} & \eaSecond{94.80} & \eaBest{3.90} & \eaBest{55.58} & \eaSecond{23.75}\eaGain{} & \eaSecond{80.60} & \eaBest{17.00} & \eaSecond{342.87} \\
\eaBand\textbf{EraseAnything} & \eaBest{34.31}\eaGain{{$\uparrow$2.15}} & \eaBest{95.02} & 5.53 & 94.04 & \eaBest{25.64}\eaGain{{$\uparrow$1.89}} & \eaBest{80.78} & 21.27 & \eaBest{272.75} \\
\bottomrule
\end{tabular*}
\end{table*}

Table~\ref{tab:local_reconstruction} compares PSNR, SSIM~\cite{ssim}, AlexNet LPIPS~\cite{lpips}, and I3D FVD~\cite{fvd} on 60 ROSE and 43 VOR-Eval videos. We evaluate VACE~\cite{vace}, MiniMax-Remover~\cite{minimax}, and DiffuEraser~\cite{diffueraser} on full sequences. For ROSE and EffectErase, the published results use models trained on the corresponding benchmark training split. Scores for ProPainter~\cite{propainter}, OmniPaint~\cite{omnipaint}, and ObjectClear~\cite{objectclear} also come from the EffectErase comparison.

\subsection{Overlay removal on EraseKeep-Bench}

Across the 200 mixed cases from 178 source groups, EraseAnything and the text-guided baselines~\cite{kiwi,lucy11,clear} use instructions, whereas the box-guided baselines~\cite{propainter,minimax,diffueraser} receive annotation-derived boxes. Appendix~\ref{sec:supp_overlay_inputs} details native inference settings and output alignment.

Table~\ref{tab:overlay_results} separates covered-content recovery, preservation, and whole-frame reconstruction. EraseAnything reaches 29.92~dB overall Edit PSNR and the lowest Keep MAE, showing that stronger recovery of covered pixels accompanies better preservation of the surrounding scene. Edit PSNR drops on the 105--389~s videos, but the model retains a 3.31~dB lead over box-guided ProPainter, compared with 3.80~dB on short videos. It also achieves the lowest Edit TDE in both partitions. Over all 200 clips, the gain over ProPainter is 3.74~dB in Edit PSNR (95\% CI $[3.39,4.10]$), and Edit TDE decreases by $0.55\times10^{-2}$ (95\% CI $[0.47,0.63]\times10^{-2}$). Relative to MiniMax-Remover, the strongest Keep MAE baseline, Keep MAE decreases by $0.23\times10^{-2}$ (95\% CI $[0.20,0.27]\times10^{-2}$). The intervals come from 10,000 paired bootstrap resamples over the 178 source groups. Each group contributes equally, so the 20 long videos receive no extra weight for their duration.

\begin{table*}[!t]
\eaTableSetup
\caption{Mixed-overlay results by duration and overall. LPIPS, MAE, and TDE are scaled by $10^{2}$, while PSNR is in dB. Bold and underlining mark the best and second-best scores. $^{\dagger}$~Box guidance. $^{\ddagger}$~Native subtitle instruction. Arrows give gains over the best baseline before rounding. Ranks use displayed values.}
\label{tab:overlay_results}
\begin{tabular*}{\eaTableWidth}{@{\extracolsep{\fill}}lrrrrr@{\hspace{10pt}}rrrrr@{}}
\toprule
\multirow{2}{*}{\textbf{Method}} & \multicolumn{5}{c}{\textbf{Edit and preservation}} & \multicolumn{5}{c}{\textbf{Full frame}} \\
\cmidrule(lr){2-6}\cmidrule(l){7-11}
 & \multicolumn{1}{c}{PSNR $\uparrow$} & SSIM $\uparrow$ & \multicolumn{1}{c}{LPIPS $\downarrow$} & \multicolumn{1}{c}{Keep MAE $\downarrow$} & \multicolumn{1}{c}{TDE $\downarrow$} & \multicolumn{1}{c}{PSNR $\uparrow$} & SSIM $\uparrow$ & LPIPS $\downarrow$ & MAE $\downarrow$ & TDE $\downarrow$ \\
\midrule
\multicolumn{11}{l}{\emph{All mixed videos (200)}} \\
\midrule
Lucy-Edit 1.1 & 9.66\eaGain{} & 0.23 & 10.57\eaGain{} & 3.18\eaGain{} & 6.50\eaGain{} & 20.97\eaGain{} & 0.86 & 20.17 & 4.00 & 3.00 \\
CLEAR$^{\ddagger}$ & 14.30\eaGain{} & 0.65 & 5.67\eaGain{} & 6.91\eaGain{} & 3.53\eaGain{} & 20.97\eaGain{} & 0.85 & 13.79 & 7.23 & 2.18 \\
Kiwi-Instruct & 15.86\eaGain{} & 0.62 & 4.53\eaGain{} & 6.34\eaGain{} & 4.86\eaGain{} & 20.08\eaGain{} & 0.76 & 16.18 & 6.51 & 3.87 \\
MiniMax$^{\dagger}$ & 25.05\eaGain{} & 0.85 & 0.79\eaGain{} & \eaSecond{0.98}\eaGain{} & 3.24\eaGain{} & \eaSecond{33.48}\eaGain{} & \eaSecond{0.96} & \eaSecond{2.74} & \eaSecond{1.09} & 1.56 \\
DiffuEraser$^{\dagger}$ & 25.78\eaGain{} & \eaSecond{0.86} & \eaSecond{0.69}\eaGain{} & 1.20\eaGain{} & 3.13\eaGain{} & 32.91\eaGain{} & 0.94 & 3.09 & 1.30 & 1.64 \\
ProPainter$^{\dagger}$ & \eaSecond{26.18}\eaGain{} & \eaSecond{0.86} & \eaSecond{0.69}\eaGain{} & 1.06\eaGain{} & \eaSecond{2.77}\eaGain{} & 33.01\eaGain{} & 0.94 & 4.16 & 1.15 & \eaSecond{1.37} \\
\eaBand\textbf{EraseAnything} & \eaBest{29.92}\eaGain{{$\uparrow$3.74}} & \eaBest{0.90} & \eaBest{0.32}\eaGain{} & \eaBest{0.75}\eaGain{} & \eaBest{2.22}\eaGain{} & \eaBest{37.58}\eaGain{} & \eaBest{0.97} & \eaBest{1.53} & \eaBest{0.80} & \eaBest{1.16} \\
\midrule
\multicolumn{11}{l}{\emph{Short mixed videos (180)}} \\
\midrule
Lucy-Edit 1.1 & 9.65\eaGain{} & 0.24 & 10.77\eaGain{} & 3.18\eaGain{} & 6.40\eaGain{} & 20.98\eaGain{} & 0.87 & 20.06 & 3.99 & 2.86 \\
CLEAR$^{\ddagger}$ & 14.13\eaGain{} & 0.65 & 5.96\eaGain{} & 7.05\eaGain{} & 3.47\eaGain{} & 20.85\eaGain{} & 0.85 & 14.14 & 7.38 & 2.06 \\
Kiwi-Instruct & 16.16\eaGain{} & 0.63 & 4.50\eaGain{} & 6.35\eaGain{} & 4.64\eaGain{} & 20.28\eaGain{} & 0.76 & 16.22 & 6.51 & 3.62 \\
MiniMax$^{\dagger}$ & 25.50\eaGain{} & 0.86 & 0.78\eaGain{} & \eaSecond{0.93}\eaGain{} & 3.07\eaGain{} & \eaSecond{33.90}\eaGain{} & \eaSecond{0.96} & \eaSecond{2.62} & \eaSecond{1.05} & 1.46 \\
DiffuEraser$^{\dagger}$ & 26.35\eaGain{} & \eaSecond{0.87} & \eaSecond{0.67}\eaGain{} & 1.16\eaGain{} & 3.00\eaGain{} & 33.35\eaGain{} & 0.94 & 2.97 & 1.25 & 1.56 \\
ProPainter$^{\dagger}$ & \eaSecond{26.52}\eaGain{} & 0.86 & 0.69\eaGain{} & 1.02\eaGain{} & \eaSecond{2.65}\eaGain{} & 33.33\eaGain{} & 0.94 & 4.13 & 1.11 & \eaSecond{1.29} \\
\eaBand\textbf{EraseAnything} & \eaBest{30.32}\eaGain{{$\uparrow$3.80}} & \eaBest{0.91} & \eaBest{0.31}\eaGain{{$\uparrow$0.35}} & \eaBest{0.71}\eaGain{{$\uparrow$0.22}} & \eaBest{2.12}\eaGain{{$\uparrow$0.54}} & \eaBest{37.96}\eaGain{{$\uparrow$4.06}} & \eaBest{0.97} & \eaBest{1.46} & \eaBest{0.77} & \eaBest{1.08} \\
\midrule
\multicolumn{11}{l}{\emph{Long mixed videos (20)}} \\
\midrule
Lucy-Edit 1.1 & 9.70\eaGain{} & 0.18 & 8.90\eaGain{} & 3.25\eaGain{} & 7.40\eaGain{} & 20.87\eaGain{} & 0.81 & 21.12 & 4.04 & 4.26 \\
CLEAR$^{\ddagger}$ & 15.86\eaGain{} & 0.69 & 3.10\eaGain{} & 5.65\eaGain{} & 4.20\eaGain{} & 22.14\eaGain{} & 0.85 & 10.65 & 5.90 & 3.19 \\
Kiwi-Instruct & 13.33\eaGain{} & 0.50 & 4.89\eaGain{} & 6.34\eaGain{} & 6.90\eaGain{} & 18.29\eaGain{} & 0.69 & 15.96 & 6.58 & 6.14 \\
MiniMax$^{\dagger}$ & 21.21\eaGain{} & 0.79 & 0.84\eaGain{} & \eaSecond{1.39}\eaGain{} & 4.78\eaGain{} & 29.78\eaGain{} & \eaSecond{0.93} & \eaSecond{3.82} & \eaSecond{1.53} & 2.46 \\
DiffuEraser$^{\dagger}$ & 20.94\eaGain{} & 0.77 & 0.86\eaGain{} & 1.58\eaGain{} & 4.36\eaGain{} & 29.17\eaGain{} & 0.91 & 4.11 & 1.73 & 2.37 \\
ProPainter$^{\dagger}$ & \eaSecond{23.20}\eaGain{} & \eaSecond{0.81} & \eaSecond{0.68}\eaGain{} & 1.44\eaGain{} & \eaSecond{3.89}\eaGain{} & \eaSecond{30.05}\eaGain{} & 0.92 & 4.61 & \eaSecond{1.53} & \eaSecond{2.13} \\
\eaBand\textbf{EraseAnything} & \eaBest{26.51}\eaGain{{$\uparrow$3.31}} & \eaBest{0.85} & \eaBest{0.35}\eaGain{{$\uparrow$0.33}} & \eaBest{1.05}\eaGain{{$\uparrow$0.34}} & \eaBest{3.19}\eaGain{{$\uparrow$0.70}} & \eaBest{34.19}\eaGain{{$\uparrow$4.14}} & \eaBest{0.95} & \eaBest{2.12} & \eaBest{1.12} & \eaBest{1.86} \\
\bottomrule
\end{tabular*}
\end{table*}

\IdentityResults

\needspace{4\baselineskip}
\subsubsection{How does recovery vary by overlay type?}
\begin{figure*}[!t]
\centering
\resizebox{.93\linewidth}{!}{\input{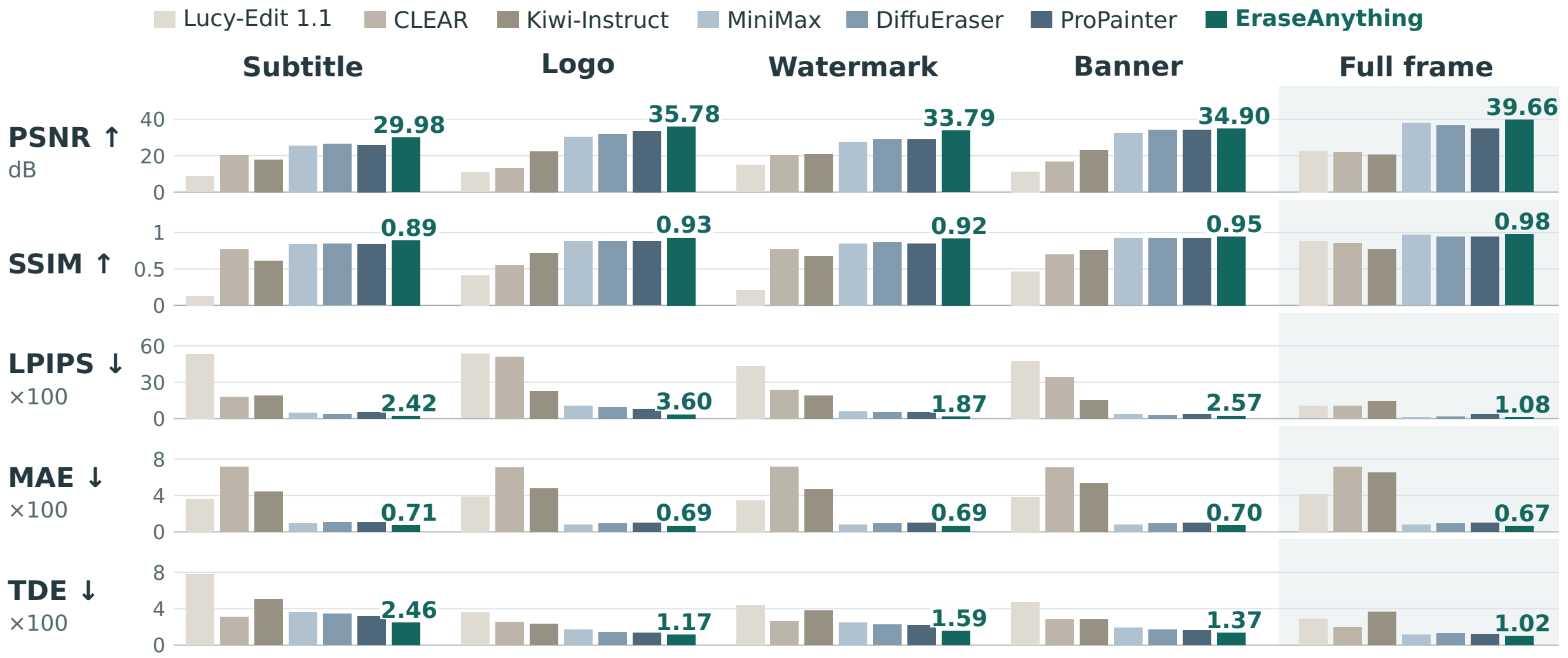}}
\caption{Recovery and preservation by overlay type. For subtitles, logos, watermarks, and banners, MAE measures error outside the overlay, while the other four metrics measure reconstruction inside it. The shaded column reports full-frame scores. Method order and the scale for each metric are shared across columns. Exact values appear in Table~\ref{tab:supp_category_metrics}.}
\label{fig:overlay_categories}
\end{figure*}

Figure~\ref{fig:overlay_categories} and Table~\ref{tab:supp_category_metrics} break out subtitles, logos, watermarks, and banners. The Edit PSNR gap between EraseAnything and the strongest listed baseline is 4.80~dB for watermarks and 0.55~dB for banners. For EraseAnything, subtitles yield the lowest Edit PSNR (29.98~dB) and the highest Edit TDE. Keep MAE stays below $0.72\times10^{-2}$ across all four categories.

\begin{table*}[!tp]
\eaTableSetup
\caption{Results by overlay category and for full frames. The four overlay panels report PSNR, SSIM, LPIPS, and TDE in the edited region and Keep MAE outside it, while the final panel scores the full frame. PSNR is in dB. The set of completed source groups varies by method. $\dagger$ denotes GT-box guidance and $\ddagger$ denotes CLEAR's fixed subtitle prompt.}
\label{tab:supp_category_metrics}
\begin{tabular*}{\eaTableWidth}{@{\extracolsep{\fill}}lrrrrr@{\hspace{.8em}}rrrrr@{}}
\toprule
 & \multicolumn{5}{c}{\textbf{Subtitle}} & \multicolumn{5}{c}{\textbf{Logo}} \\
\cmidrule(lr){2-6}\cmidrule(lr){7-11}
\textbf{Method} & PSNR $\uparrow$ & SSIM $\uparrow$ & LPIPS $\downarrow$ & Keep MAE $\downarrow$ & TDE $\downarrow$ & PSNR $\uparrow$ & SSIM $\uparrow$ & LPIPS $\downarrow$ & Keep MAE $\downarrow$ & TDE $\downarrow$ \\
\midrule
Lucy & 8.579 & 0.1257 & 0.5307 & 0.03614 & 0.07799 & 10.777 & 0.4153 & 0.5343 & 0.03894 & 0.03608 \\
CLEAR$^{\ddagger}$ & 20.046 & 0.7659 & 0.1819 & 0.07145 & 0.03127 & 13.163 & 0.5542 & 0.5101 & 0.07094 & 0.02581 \\
Kiwi & 17.827 & 0.6137 & 0.1892 & 0.04440 & 0.05085 & 22.429 & 0.7205 & 0.2296 & 0.04773 & 0.02322 \\
MiniMax$^{\dagger}$ & 25.289 & 0.8422 & 0.0477 & 0.00910 & 0.03590 & 30.189 & 0.8794 & 0.1092 & 0.00831 & 0.01679 \\
DiffuEraser$^{\dagger}$ & 26.421 & 0.8457 & 0.0406 & 0.01053 & 0.03460 & 31.580 & 0.8801 & 0.0978 & 0.00969 & 0.01438 \\
ProPainter$^{\dagger}$ & 25.896 & 0.8354 & 0.0533 & 0.01063 & 0.03194 & 33.554 & 0.8805 & 0.0830 & 0.01039 & 0.01342 \\
\eaBand\textbf{EraseAnything} & 29.982 & 0.8913 & 0.0242 & 0.00712 & 0.02460 & 35.778 & 0.9311 & 0.0360 & 0.00689 & 0.01171 \\
\midrule
 & \multicolumn{5}{c}{\textbf{Watermark}} & \multicolumn{5}{c}{\textbf{Banner}} \\
\cmidrule(lr){2-6}\cmidrule(lr){7-11}
\textbf{Method} & PSNR $\uparrow$ & SSIM $\uparrow$ & LPIPS $\downarrow$ & Keep MAE $\downarrow$ & TDE $\downarrow$ & PSNR $\uparrow$ & SSIM $\uparrow$ & LPIPS $\downarrow$ & Keep MAE $\downarrow$ & TDE $\downarrow$ \\
\midrule
Lucy & 14.805 & 0.2096 & 0.4321 & 0.03487 & 0.04343 & 11.276 & 0.4655 & 0.4753 & 0.03782 & 0.04694 \\
CLEAR$^{\ddagger}$ & 20.367 & 0.7697 & 0.2395 & 0.07150 & 0.02609 & 16.890 & 0.7023 & 0.3447 & 0.07109 & 0.02860 \\
Kiwi & 20.999 & 0.6725 & 0.1889 & 0.04685 & 0.03792 & 23.076 & 0.7625 & 0.1541 & 0.05360 & 0.02831 \\
MiniMax$^{\dagger}$ & 27.701 & 0.8494 & 0.0617 & 0.00833 & 0.02470 & 32.394 & 0.9246 & 0.0374 & 0.00816 & 0.01933 \\
DiffuEraser$^{\dagger}$ & 28.969 & 0.8617 & 0.0563 & 0.00965 & 0.02296 & 34.342 & 0.9310 & 0.0297 & 0.00943 & 0.01706 \\
ProPainter$^{\dagger}$ & 28.993 & 0.8445 & 0.0548 & 0.01040 & 0.02189 & 34.015 & 0.9256 & 0.0377 & 0.01021 & 0.01652 \\
\eaBand\textbf{EraseAnything} & 33.789 & 0.9174 & 0.0187 & 0.00694 & 0.01588 & 34.896 & 0.9464 & 0.0257 & 0.00700 & 0.01365 \\
\midrule
 & \multicolumn{10}{c}{\textbf{Frame preservation (full frame)}} \\
\cmidrule(lr){2-11}
\textbf{Method} & \multicolumn{2}{r}{PSNR $\uparrow$} & \multicolumn{2}{r}{SSIM $\uparrow$} & \multicolumn{2}{r}{LPIPS $\downarrow$} & \multicolumn{2}{r}{MAE $\downarrow$} & \multicolumn{2}{r}{TDE $\downarrow$} \\
\midrule
Lucy & \multicolumn{2}{r}{22.739} & \multicolumn{2}{r}{0.8871} & \multicolumn{2}{r}{0.1045} & \multicolumn{2}{r}{0.04152} & \multicolumn{2}{r}{0.02911} \\
CLEAR$^{\ddagger}$ & \multicolumn{2}{r}{21.786} & \multicolumn{2}{r}{0.8574} & \multicolumn{2}{r}{0.1061} & \multicolumn{2}{r}{0.07159} & \multicolumn{2}{r}{0.02014} \\
Kiwi & \multicolumn{2}{r}{20.506} & \multicolumn{2}{r}{0.7656} & \multicolumn{2}{r}{0.1438} & \multicolumn{2}{r}{0.06539} & \multicolumn{2}{r}{0.03670} \\
MiniMax$^{\dagger}$ & \multicolumn{2}{r}{38.182} & \multicolumn{2}{r}{0.9690} & \multicolumn{2}{r}{0.0132} & \multicolumn{2}{r}{0.00805} & \multicolumn{2}{r}{0.01185} \\
DiffuEraser$^{\dagger}$ & \multicolumn{2}{r}{36.608} & \multicolumn{2}{r}{0.9485} & \multicolumn{2}{r}{0.0197} & \multicolumn{2}{r}{0.00922} & \multicolumn{2}{r}{0.01318} \\
ProPainter$^{\dagger}$ & \multicolumn{2}{r}{34.718} & \multicolumn{2}{r}{0.9449} & \multicolumn{2}{r}{0.0404} & \multicolumn{2}{r}{0.01022} & \multicolumn{2}{r}{0.01195} \\
\eaBand\textbf{EraseAnything} & \multicolumn{2}{r}{39.661} & \multicolumn{2}{r}{0.9769} & \multicolumn{2}{r}{0.0108} & \multicolumn{2}{r}{0.00671} & \multicolumn{2}{r}{0.01017} \\
\bottomrule
\end{tabular*}
\end{table*}

\subsection{Regional object evaluation}
\CompleteObjectResults

\subsection{Ablation study}
\label{sec:ablations}
We match initialization, optimizer, update count, batch size, and samples except when varying the task mix. For object removal, Appendix~\ref{sec:ablation_protocol} specifies the PSNR reference used in the ablations. For overlays, the full objective reaches 30.20~dB on a fixed, stratified subset of 60 short mixed clips with zero input masks. Table~\ref{tab:overlay_results} reports 30.32~dB across all 180 short clips.

\noindent\textbf{Effect of condition interactions.} Replacing additive conditioning with bidirectional streams improves all three metrics in Table~\ref{tab:ablation_conditioning}. Blocking attention from conditioning tokens to the noisy target further lowers Keep MAE by 7.7\%. It also reduces error beyond the object mask, indicating that better preservation can coexist with more complete removal.

\begin{table}[!tbp]
\begin{ablationtable}
\eaTableSetup
\caption{Condition interaction with occupancy loss. Out.: ROSE outside-change MAE. MAE is scaled by $10^2$, and PSNR is in dB.}
\label{tab:ablation_conditioning}
\begin{tabularx}{\eaTableWidth}{@{}l*{3}{>{\raggedleft\arraybackslash}X}@{}}
\toprule
\textbf{Conditioning} & Out. MAE $\downarrow$ & Edit PSNR $\uparrow$ & Keep MAE $\downarrow$ \\
\midrule
Additive & 3.28 & 29.25 & 0.86 \\
Streams, bidirectional & 3.02 & 29.78 & 0.79 \\
\eaBand\textbf{Streams, asymmetric} & 2.86 & 30.20 & 0.73 \\
\bottomrule
\end{tabularx}
\end{ablationtable}
\end{table}

\noindent\textbf{Effect of paired-change weighting.} Changing $3/2/1$ to $3/1/1$ in Table~\ref{tab:ablation_supervision} retains object emphasis and full-frame supervision, isolating the weight on paired changes outside the annotation. Restoring this weight lowers ROSE outside-change MAE by 16.2\%, while uniform weights also increase the error relative to the full objective. Paired changes thus provide a useful training signal beyond the object mask.

\needspace{10\baselineskip}
\begin{ablationtable}
\eaTableSetup
\caption{Reconstruction losses. Out.: ROSE outside-change MAE. MAE and TDE are scaled by $10^2$, and PSNR is in dB.}
\label{tab:ablation_supervision}
\begin{tabularx}{\eaTableWidth}{@{}l*{4}{>{\raggedleft\arraybackslash}X}@{}}
\toprule
\textbf{Supervision} & \shortstack{Out.\\MAE $\downarrow$} & \shortstack{Edit\\PSNR $\uparrow$} & \shortstack{Keep\\MAE $\downarrow$} & \shortstack{Edit\\TDE $\downarrow$} \\
\midrule
\eaBand\textbf{Full objective} & 2.86 & 30.20 & 0.73 & 2.12 \\
w/o assoc. weighting & 3.41 & 30.02 & 0.73 & 2.13 \\
w/o temporal loss & 2.95 & 29.89 & 0.75 & 2.68 \\
w/o clean estimates & 3.05 & 29.62 & 0.76 & 2.34 \\
Uniform weights & 3.25 & 29.72 & 0.79 & 2.18 \\
\bottomrule
\end{tabularx}
\end{ablationtable}

\noindent\textbf{Effect of trajectory supervision.} Table~\ref{tab:ablation_supervision} also distinguishes appearance and temporal supervision. Removing clean-estimate losses lowers Edit PSNR, showing the benefit of supervising intermediate predictions. Removing the temporal loss raises Edit TDE from 2.12 to 2.68 with temporal attention retained. Thus, temporal architecture and endpoint appearance supervision benefit from an explicit objective on reconstructed frame differences.

\begin{figure}[!htbp]
\centering
\includegraphics[width=.95\columnwidth,height=.4\textheight,keepaspectratio]{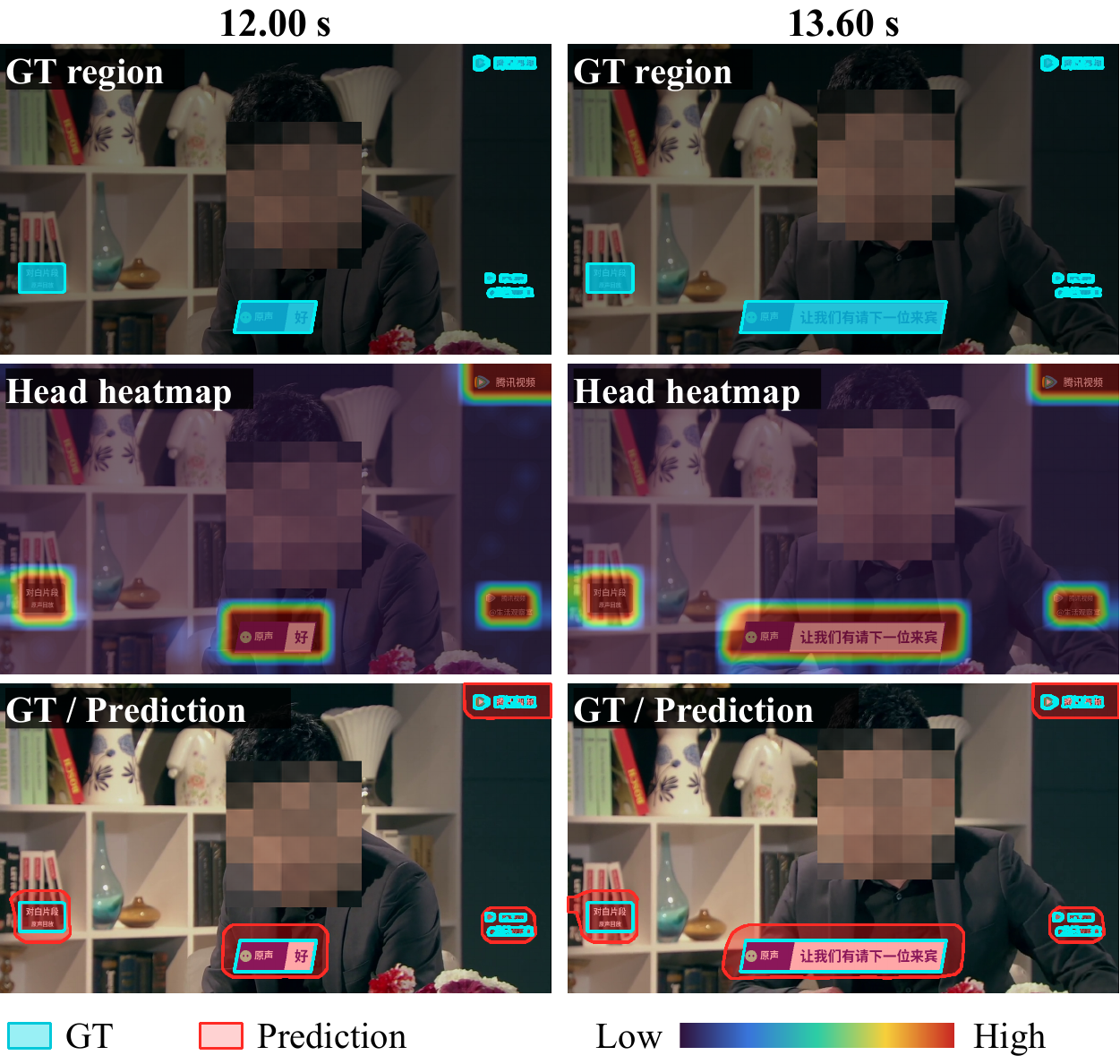}
\caption{Occupancy maps from the localization ablation on a development clip with no spatial input. Rows show pooled ground truth, probabilities averaged over four seeds at the first Euler call, and their comparison. Cyan marks ground truth and red marks predictions at a threshold of 0.5. Responses follow the subtitles as they change.}
\label{fig:occupancy_prediction}
\end{figure}

\begin{ablationtable}
\eaTableSetup
\caption{Four-call trajectory optimization. ROSE, VOR, and Edit report PSNR (dB), while Edit TDE is scaled by $10^2$.}
\label{tab:ablation_rollout}
\begin{tabularx}{\eaTableWidth}{@{}l*{4}{>{\raggedleft\arraybackslash}X}@{}}
\toprule
\textbf{Training} & ROSE $\uparrow$ & VOR $\uparrow$ & Edit $\uparrow$ & TDE $\downarrow$ \\
\midrule
Flow matching & 32.91 & 24.35 & 28.60 & 2.62 \\
Detached rollout & 33.95 & 25.10 & 29.75 & 2.30 \\
\eaBand\textbf{Full rollout} & 34.31 & 25.39 & 30.20 & 2.12 \\
\bottomrule
\end{tabularx}
\end{ablationtable}

\noindent\textbf{Effect of trajectory differentiation.} Detached and full rollouts in Table~\ref{tab:ablation_rollout} differ only in gradient propagation \mbox{between} calls, sharing updates, losses, and four-call inference. Full differentiation adds 0.45~dB overlay Edit PSNR and reduces Edit TDE by 7.8\%, linking better appearance and temporal reconstruction to training early velocities through their later consequences, within the same inference budget.

\begin{ablationtable}
\eaTableSetup
\caption{Input-cue sensitivity of the same model. Out.: outside-change MAE, scaled by $10^2$. PSNR is in dB.}
\label{tab:ablation_masks}
\begin{tabularx}{\eaTableWidth}{@{}l*{4}{>{\raggedleft\arraybackslash}X}@{}}
\toprule
 & \multicolumn{2}{c}{\textbf{ROSE}} & \multicolumn{2}{c}{\textbf{VOR-Eval}} \\
\cmidrule(lr){2-3}\cmidrule(l){4-5}
\textbf{Input selection} & PSNR $\uparrow$ & Out.\ MAE $\downarrow$ & PSNR $\uparrow$ & Out.\ MAE $\downarrow$ \\
\midrule
\eaBand\textbf{Exact mask} & 34.31 & 2.86 & 25.39 & 6.61 \\
Dilated mask & 34.06 & 2.97 & 25.15 & 6.82 \\
Eroded mask & 32.80 & 3.30 & 23.95 & 7.41 \\
Bounding box & 33.29 & 3.51 & 24.58 & 7.62 \\
No mask & 31.91 & 4.02 & 23.51 & 8.21 \\
\bottomrule
\end{tabularx}
\end{ablationtable}

\noindent\textbf{Effect of spatial selection.} \label{sec:cue-sensitivity} Table~\ref{tab:ablation_masks} varies only the input cue, keeping the model, instruction, target, and scoring regions fixed. Dilation adds background, while erosion removes target evidence. Their ROSE PSNR penalties are 0.25 and 1.51~dB, respectively, with the same ordering on VOR-Eval. On both datasets, boxes also outperform removing the spatial input. Retaining target evidence thus matters more than boundary precision: a broad cue preserves the instance, whereas erosion weakens target identification.

\noindent\textbf{Effect of occupancy supervision.} Occupancy supervision improves Edit PSNR by 1.26~dB with bidirectional attention and 1.15~dB with asymmetric attention (Table~\ref{tab:ablation_occupancy}). With supervision enabled, asymmetric attention reduces Keep MAE from 0.79 to 0.73 ($\times10^2$). In Fig.~\ref{fig:occupancy_prediction}, the response tracks the changing subtitles and persistent graphics while remaining low over most of the person and shelves.

\begin{ablationtable}
\eaTableSetup
\caption{Occupancy supervision and attention direction. Keep MAE is scaled by $10^2$, and PSNR is in dB.}
\label{tab:ablation_occupancy}
\label{tab:ablation_interaction}
\begin{tabularx}{\eaTableWidth}{@{}ll*{2}{>{\raggedleft\arraybackslash}X}@{}}
\toprule
\textbf{Attention} & Occupancy & Edit PSNR $\uparrow$ & Keep MAE $\downarrow$ \\
\midrule
Bidirectional & Without & 28.52 & 0.82 \\
Bidirectional & With & 29.78 & 0.79 \\
Asymmetric & Without & 29.05 & 0.81 \\
\eaBand\textbf{Asymmetric} & With & 30.20 & 0.73 \\
\bottomrule
\end{tabularx}
\end{ablationtable}

\JointTrainingResults

\subsection{Inference budget and computational cost}
\InferenceBudgetResults
\ModelCostResults

\subsubsection{Throughput on fixed full-length clips}
On a single A100 80\,GB, EraseAnything processes one 240-frame object clip at 3.69 FPS and one 240-frame overlay clip at 4.00 FPS. These are $6.53\times$ the throughput of EffectErase on the object clip and $2.47\times$ that of Kiwi-Edit Instruct on the overlay clip. Table~\ref{tab:inference_throughput} gives the full timing results at $832\times480$, including conditioning, encoding, sampling, and decoding.

\begin{figure*}[tbp]
\centering
\includegraphics[width=.98\linewidth]{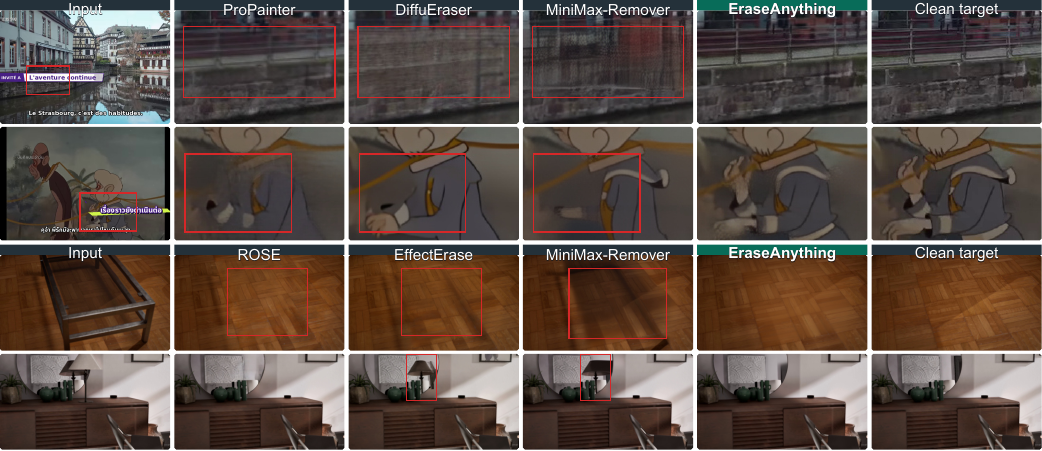}
\caption{Overlay removal (top) and full-frame object removal (bottom), with red boxes marking the overlay crops and baseline artifacts. For the ROSE glass table and the lamp in front of a mirror, EraseAnything leaves fewer visible remnants and more closely matches the texture and geometry of the clean targets.}
\label{fig:qualitative}
\end{figure*}
\begin{ablationtable}
\eaTableSetup
\caption{Fixed-clip throughput and time per output frame ($1000/\mathrm{FPS}$). Dashes indicate unmeasured pairs.}
\label{tab:inference_throughput}
\begin{tabular*}{\eaTableWidth}{@{\extracolsep{\fill}}lrrrr@{}}
\toprule
& \multicolumn{2}{c}{\textbf{Object removal}} & \multicolumn{2}{c}{\textbf{Overlay removal}} \\
\cmidrule(lr){2-3}\cmidrule(lr){4-5}
\textbf{Method} & FPS $\uparrow$ & ms/frame $\downarrow$ & FPS $\uparrow$ & ms/frame $\downarrow$ \\
\midrule
ROSE & 0.441 & 2267.57 & -- & -- \\
EffectErase & 0.565 & 1769.91 & -- & -- \\
Lucy-Edit 1.1 & -- & -- & 0.446 & 2242.15 \\
Kiwi-Edit Instruct & -- & -- & 1.621 & 616.90 \\
DiffuEraser & -- & -- & 2.358 & 424.09 \\
CLEAR & -- & -- & 2.572 & 388.80 \\
MiniMax-Remover & 1.872 & 534.19 & 2.707 & 369.41 \\
ProPainter & -- & -- & 3.670 & 272.48 \\
\eaBand\textbf{EraseAnything} & \eaBest{3.692} & \eaBest{270.86} & \eaBest{3.998} & \eaBest{250.13} \\
\bottomrule
\end{tabular*}
\end{ablationtable}

\subsection{Qualitative study}
Figure~\ref{fig:four_step_sampling} separates the current state from the clean video predicted at each call. In the first object estimate, grass is already visible in place of the person, even though the state passed to the next call is still noisy. In the overlay example, the clean estimates reveal the grass below the dog while retaining the nearby leg. The state and estimate coincide at the last call because the final Euler update takes the noise level to zero.

Figure~\ref{fig:qualitative} shows how an erased overlay can leave an error even after its lettering disappears. In the railing scene, a smooth fill weakens the pattern formed by the posts, while in the cartoon scene competing methods distort the outline. EraseAnything more closely follows the texture and boundaries of the clean targets in both cases.

In the object examples, residual shadows and fragments of the glass table interrupt the floor pattern in several baseline outputs. In the mirror scene, EffectErase and MiniMax leave the lamp visible, while ROSE and EraseAnything remove it. The floor pattern and cabinet edges in the clean targets help distinguish a convincing reconstruction from one that merely hides the object. Appendix~\ref{sec:supp_qualitative} shows further comparisons.

\RealVideoDiagnostics

\section{Conclusion}
\label{sec:conclusion}

An object mask can miss a reflection, while a subtitle instruction gives no location at all. EraseAnything addresses both cases by using the cue to identify the target and paired clean videos to supervise the complete edit. Paired-change weighting emphasizes effects beyond object boundaries, and occupancy supervision helps localize overlays. Asymmetric attention keeps scene evidence available as the model refines its prediction through four jointly optimized updates. Among the methods compared, EraseAnything achieves the highest PSNR on ROSE and VOR-Eval. On mixed overlays in EraseKeep-Bench, it combines the highest Edit PSNR with the lowest background error. On the object benchmarks, however, the reduction in error on associated effects comes with a small increase in error on the remaining background relative to the unchanged source. Mistaking an electronic sign for an overlay further illustrates why preserving scene content requires understanding the role of text in the video.

{\footnotesize
\setlength{\bibsep}{0pt}
\linespread{.96}\selectfont

}
\twocolumn[{\centering\Large\bfseries Supplementary Material\par\medskip}]
\appendix

\setcounter{table}{0}
\setcounter{figure}{0}
\setcounter{equation}{0}
\renewcommand{\thetable}{S\arabic{table}}
\renewcommand{\thefigure}{S\arabic{figure}}
\renewcommand{\theequation}{S\arabic{equation}}
\renewcommand{\theHtable}{supp.\arabic{table}}
\renewcommand{\theHfigure}{supp.\arabic{figure}}
\renewcommand{\theHequation}{supp.\arabic{equation}}

\begin{figure*}[p]
\section{Additional visual \mbox{comparisons}}
\label{sec:supp_qualitative}
Figures~\ref{fig:supp_structure}--\ref{fig:supp_instruction} show how each method handles occluded structures, moving overlays and object-associated effects.
\medskip
\noindent\begin{minipage}[c]{.732\linewidth}
\includegraphics[width=\linewidth]{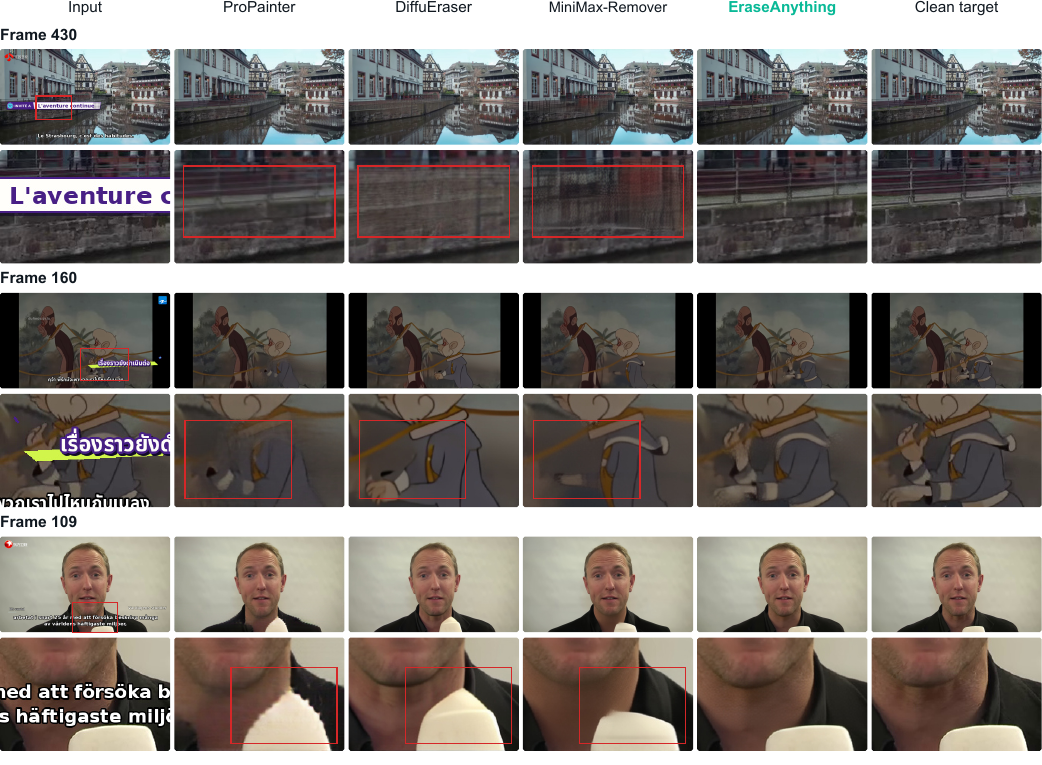}
\end{minipage}\hfill\begin{minipage}[c]{.237\linewidth}

\captionsetup{justification=raggedright,singlelinecheck=false}
\caption{Restoring scene structure beneath overlays. Red boxes locate the matched crops and mark reconstruction errors. In the railing, cartoon and microphone examples, EraseAnything follows the contours in the clean target more closely. Frame indices are zero-based.}
\label{fig:supp_structure}
\end{minipage}\par\vspace{7pt}
\noindent\begin{minipage}[c]{.732\linewidth}
\includegraphics[width=\linewidth]{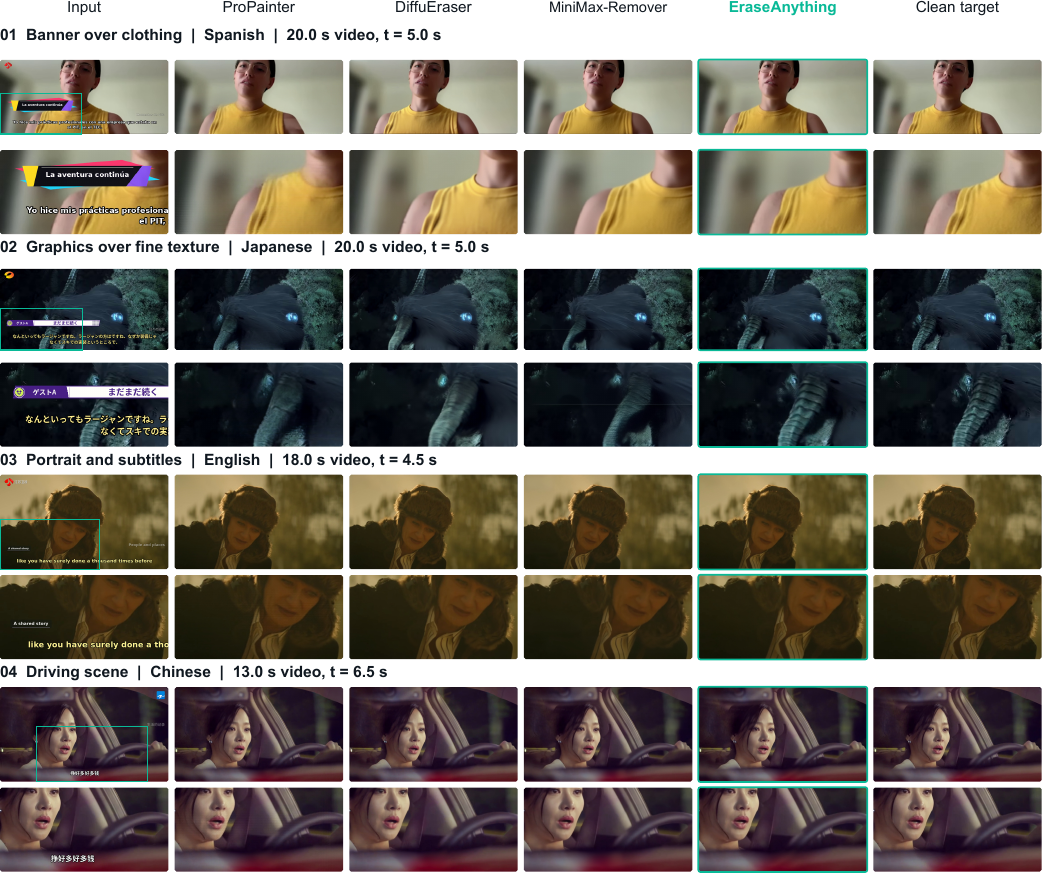}
\end{minipage}\hfill\begin{minipage}[c]{.237\linewidth}
\captionsetup{justification=raggedright,singlelinecheck=false}
\caption{Short videos with Spanish, Japanese, English and Chinese speech. Each full frame is followed by a detail from the input box. The same crop across methods shows how well each editor recovers the material beneath the overlay.}
\label{fig:supp_overlay_1}
\end{minipage}

\end{figure*}

\noindent\textbf{Overview.}
This supplementary material details the model, data, and evaluation procedures and extends the quantitative and visual analysis of complete erasure and scene preservation.
\begin{itemize}
\setlength{\itemsep}{1pt}
\setlength{\parskip}{0pt}
\item \hyperref[sec:supp_model]{\textbf{Section A. Method and implementation}} describes conditioning, localization supervision, and four-call reconstruction.
\item \hyperref[sec:supp_training]{\textbf{Section B. Training data and optimization}} gives data composition, sampling, and optimization settings.
\item \hyperref[sec:benchmark_construction_details]{\textbf{Section C. EraseKeep-Bench construction}} explains the six task variants, multilingual overlays, and exact edit supports.
\item \hyperref[sec:protocol_details]{\textbf{Section D. Evaluation protocols}} specifies model inputs, inference settings, metric preprocessing, and aggregation.
\item \hyperref[sec:ablation_details]{\textbf{Section E. Throughput protocol}} describes the protocol for Table~\ref{tab:inference_throughput}.
\item \hyperref[sec:supp_qualitative]{\textbf{Section~\ref*{sec:supp_qualitative}. Additional visual comparisons}} compares recovery beneath overlays and removal of object shadows and illumination.
\end{itemize}

\section{Method and implementation details}
\label{sec:supp_model}

EraseAnything predicts a clean video from a source video $x$, an erasure instruction $p$, and a spatial cue $M_{\mathrm{in}}$. An instance can be selected by a mask or by a bounding box rasterized into the same input interface. For automatic overlay removal, $M_{\mathrm{in}}=0$ and the instruction specifies the target category. Paired clean video $y$ supervises reconstruction throughout the frame, including associated changes beyond the supplied cue.

\subsection{Condition encoding and stream interactions}

The frozen Qwen2.5-VL-3B encoder~\cite{qwen25vl} processes the video and instruction through the semantic pathway inherited from Kiwi-Edit~\cite{kiwi}. A connector maps 512 appended queries to semantic context tokens, while a frozen VAE encodes the source and the RGB-replicated spatial cue. Shared patch projection and separate type embeddings form source, selection, and reconstruction streams, denoted by $X$, $M$, and $U$. The reconstruction stream starts from Gaussian noise.

The three streams are concatenated along the sequence dimension. Their self-attention permissions are
\begin{equation}
A_{\mathrm{stream}}=
\begin{array}{c|ccc}
 Q\backslash K & X & M & U\\\hline
 X & 1 & 1 & 0\\
 M & 1 & 1 & 0\\
 U & 1 & 1 & 1
\end{array}.
\label{eq:supp_stream_attention}
\end{equation}
An entry of one permits attention from the row stream to the column stream. Reconstruction therefore reads both scene and selection evidence, while source and selection features are computed from the conditions. Each block combines this self-attention with cross-attention to the semantic context and a feed-forward network. All streams use three-dimensional rotary position encoding, with timestep zero for the source and selection tokens and the current noise timestep for the reconstruction tokens. The velocity readout operates on the resulting reconstruction stream $U$.

\subsection{Occupancy supervision}

A training-only head maps reconstruction features after the 12th DiT block to one occupancy logit per target token using layer normalization, a linear layer, GELU, and a second linear layer. The binary target map $A$ comes either from a dense mask or from the union of valid rectangles in each frame. To align the map with the DiT tokens, we follow the causal VAE time grid by treating the first frame separately and grouping subsequent frames in fours before spatial max pooling. For the pixels and frames $\Omega_q$ represented by token $q$, the target is
\begin{equation}
o_q=\max_{(t,h,w)\in\Omega_q} A_{t,h,w}.
\label{eq:supp_occupancy_target}
\end{equation}
To train the generation features to localize the target, we average binary cross-entropy separately over positive and negative cells and add a Dice term on sigmoid probabilities with coefficient $0.5$. During overlay training, annotation occupancy supplies supervision while the input spatial cue remains zero.

\subsection{Four-call reconstruction and loss aggregation}

The shared generator executes four Euler updates, following the shifted schedule of the base editor~\cite{kiwi}. Let $z^\star$ be the clean-video latent and $z_0$ Gaussian noise. With fixed encodings $\mathcal C$, the updates are
\begin{equation}
\begin{aligned}
v_j&=v_\theta(z_j,\sigma_j;\mathcal C),\\
z_{j+1}&=z_j+(\sigma_{j+1}-\sigma_j)v_j,\qquad j=0,\ldots,3,
\end{aligned}
\label{eq:supp_rollout}
\end{equation}
where $\sigma_0>\sigma_1>\sigma_2>\sigma_3>\sigma_4=0$. Training retains the computation graph across all four updates. Following differentiable sampling optimization~\cite{e2ed}, the endpoint loss trains each call through its contribution to the completed reconstruction.

Source--clean RGB differences above $0.05$ identify paired changes. After alignment to the latent grid, annotated targets receive weight three, changed regions receive weight two, and all other regions receive weight one, with the largest weight taking precedence wherever regions overlap. Write $\rho_W$ for Smooth L1 normalized by the summed region weights and latent-channel count, followed by batch averaging. The reconstruction terms are
\begin{equation}
\begin{aligned}
\mathcal L_{\mathrm{end}}&=\rho_W(z_4,z^\star),\\
\mathcal L_{\mathrm{clean}}&=\frac{1}{3}
 \sum_{j=0}^{2}\rho_W(z_j-\sigma_jv_j,z^\star),\\
\mathcal L_{\mathrm{temp}}&=\rho_{W_\Delta}(\Delta z_4,\Delta z^\star).
\end{aligned}
\label{eq:supp_loss_terms}
\end{equation}
Here $\Delta$ subtracts adjacent latent frames and $W_\Delta$ takes their maximum region weight. The complete objective is
\begin{equation}
\mathcal L=\mathcal L_{\mathrm{end}}+
0.05\mathcal L_{\mathrm{clean}}+
0.2\mathcal L_{\mathrm{temp}}+
0.1\mathcal L_{\mathrm{occ}}.
\label{eq:supp_objective}
\end{equation}
The endpoint measures the final latent, clean estimates supervise the first three predictions, and temporal supervision compares reconstructed frame differences.

\subsection{Video inference}
\label{sec:overlay_inference_details}

For an output block starting at frame $s$, the source indices are $\operatorname{clip}(s-10+i,0,T-1)$ for $i=0,\ldots,40$. For each 41-frame window, four updates reconstruct the scene, and decoded positions $10,\ldots,29$ supply the central 20 output frames. Advancing to $s+20$ makes the next block start where the previous output ends. The final block contributes $\min(20,T-s)$ frames, with source indices clamped at the boundaries and a noise seed of $42+s$ for each window. Concatenating the retained centers therefore preserves source length and temporal order for both short and long videos.

\section{Training data and optimization}
\label{sec:supp_training}

\subsection{Paired training corpus}

Joint training uses 176,362 paired examples: 16,663 from ROSE~\cite{rose}, 57,735 from VOR~\cite{effecterase}, and 101,964 overlay pairs. Sampling probabilities are $0.25$, $0.25$, and $0.50$, respectively. Object examples provide instance masks and a fixed removal instruction, whereas overlay examples provide an overlay-removal instruction and a zero input mask, allowing both settings to train the same generator under the same reconstruction objective.

The overlay corpus combines 81,964 OCR-screened examples from a 100,000-pair synthetic corpus with 20,000 additional text/watermark pairs. The first component derives from 23,079 clean input clips with aligned targets and per-frame annotations. Online augmentation supplies clean identity inputs and uses a catalog of 3,398 RGBA assets to create logo-only inputs. The same catalog supplies the benchmark logos.

\subsection{Optimization settings}
\label{sec:training_configuration}

With the VAE, semantic encoder, appended queries, and connector frozen, training uses mixed BF16 precision, gradient checkpointing, and fully sharded data parallelism. Each device processes one 41-frame example without gradient accumulation, using landscape, portrait, and square buckets to accommodate different aspect ratios. Table~\ref{tab:supp_training_settings} summarizes the optimization and supervision settings.

\begin{ablationtable}
\eaTableSetup
\caption{Training and reconstruction settings.}
\label{tab:supp_training_settings}
\begin{tabularx}{\eaTableWidth}{@{}lX@{}}
\toprule
\textbf{Setting} & Value\\
\midrule
Optimizer & AdamW~\cite{adamw}, $\beta=(0.9,0.95)$\\
DiT learning rate & $2\times10^{-6}$\\
Weight decay / warmup & $0$ / $500$ updates\\
Gradient clipping & $1.0$\\
Precision / examples per device & BF16 / $1$\\
Gradient accumulation & $1$\\
Training clip / generator calls & $41$ frames / $4$\\
Target / paired-change / background weights & $3$ / $2$ / $1$\\
Paired-change RGB threshold & $0.05$\\
Clean-estimate / temporal coefficients & $0.05$ / $0.2$\\
Occupancy weight / attachment & $0.1$ / after block $12$\\
Occupancy Dice coefficient & $0.5$\\
\bottomrule
\end{tabularx}
\end{ablationtable}

\subsection{Controls for module ablations}\label{sec:ablation_protocol}
The full-model PSNR reference in Tables~\ref{tab:ablation_rollout}, \ref{tab:ablation_masks}, and~\ref{tab:ablation_joint} uses the first 81 frames of each ROSE and VOR-Eval video at $832\times480$. Regional MAE uses full sequences. The input-cue study changes the mask at source resolution while fixing the instruction, clean target, and scoring regions from the original annotation. Boxes enclose each frame's mask. The loss study removes one supervision term at a time: uniform weighting uses $1/1/1$ for target, paired-change, and background regions, while removing associated-change weighting uses $3/1/1$. The occupancy study sets $\lambda_{\mathrm{occ}}=0$ with the semantic encoder, reconstruction losses, and inference inputs fixed.

\section{EraseKeep-Bench construction}
\label{sec:benchmark_construction_details}
\label{sec:supp_additional}

EraseKeep-Bench holds the underlying scene fixed while varying the content to erase. This pairing provides both the desired clean video and an exact spatial support for measuring reconstruction and preservation.

\subsection{Composition and task variants}
\begin{ablationtable}
\eaTableSetup
\caption{EraseKeep-Bench composition. Each background yields six task variants.}
\label{tab:benchmark_composition}
\begin{tabular*}{\eaTableWidth}{@{\extracolsep{\fill}}lrrr@{}}
\toprule
\textbf{Partition} & Backgrounds & Cases & Minutes$^{\dagger}$ \\
\midrule
Short (8--20 s) & 180 & 1,080 & 48.58 \\
Long (105--389 s) & 20 & 120 & 70.15 \\
\midrule
\textbf{Total} & 200 & 1,200 & 118.73 \\
\bottomrule
\end{tabular*}
\par\smallskip
\begin{minipage}{.95\linewidth}
\footnotesize
$^{\dagger}$Duration counts each background once across the subtitle, logo, watermark, banner, mixed, and identity variants (200 cases each). There are 178 recorded source groups, nine spoken languages, and 2,167 subtitle cues.
\end{minipage}
\end{ablationtable}

Each of the 200 backgrounds supplies six variants. A subtitle variant renders timed speech, a logo variant adds graphic marks, a watermark variant adds a superimposed mark, and a banner variant adds a larger panel. A mixed variant combines the four layers, while an identity control retains the clean background. These variants share the same frames and audio, so a change in task type does not also change the scene.

\begin{table*}[!t]
\eaTableSetup
\caption{Spoken-language distribution over the 200 backgrounds. Counts refer to backgrounds before the six task variants are rendered.}
\label{tab:supp_languages}
\begin{tabular*}{\eaTableWidth}{@{\extracolsep{\fill}}lrrrrrrrrr@{}}
\toprule
\textbf{Language} & English & Korean & Chinese & Swedish & Japanese & French & Spanish & Hindi & Thai\\
\midrule
Backgrounds & 36 & 27 & 24 & 23 & 22 & 20 & 19 & 16 & 13\\
\bottomrule
\end{tabular*}
\end{table*}

\subsection{Source selection, subtitles, and audio}
\noindent\textbf{Source preparation.}
The 200 backgrounds come from 187 source files in 178 recorded source groups. The short intervals last 8.00--20.02 seconds, and the long intervals last 105.00--388.99 seconds. We record source hashes, interval boundaries, and any fixed crop. A 1~Hz text-detector scan and contact sheets flag candidate overlays, while scene lettering stays in the background. We materialize each selected interval on a zero-start timeline, halving source frame rates above 30~fps and rounding the frame count at the resulting rate. We freeze the frames as FFV1 RGB and extract the matching audio interval separately as FLAC before remuxing. This same background supplies the clean target for all six variants.

\noindent\textbf{Subtitles and graphics.}
To obtain word timestamps, we resample a copy of the original audio to 16~kHz mono and transcribe it with Whisper large-v3~\cite{whisper} through Faster-Whisper with voice activity detection. Using pauses, duration, and rendered width, we split the transcript at word boundaries and render each cue in its original language on at most two lines with language-appropriate fonts and script shaping. We record each graphic asset as an RGBA sprite and save its identifier, position, and opacity for every frame on which it appears. This representation captures motion, partial opacity, and fade transitions.

\subsection{Alpha compositing and exact edit supports}
\noindent\textbf{Compositing.}
We blend the watermark, logo, banner, and subtitle in order. For sprite alpha $s$, frame opacity $o$, foreground channel $F$, and current background channel $B$, all in $[0,255]$, the integer blend is
\begin{equation}
\begin{aligned}
a &= \left\lfloor (s o + 127) / 255 \right\rfloor, \\
B' &= \left\lfloor [B(255-a)+Fa+127] / 255 \right\rfloor .
\end{aligned}
\end{equation}
Edit support is the union of the selected sprites' pixels with $a>0$, even where compositing leaves the RGB value unchanged. For box-assisted methods, we enclose each active sprite's support in a tight rectangle, expand it by eight native pixels on each side, clip it to the frame, and take the union for that frame. We score each method's complete decoded output.

\noindent\textbf{Pair validation.}
Alongside a frame-by-frame check for pixel equality outside the edit support, validation compares hashes of the decoded RGB frames with those of the original composites, compares decoded audio PCM with the frozen target, and checks frame counts, packet timestamps, and annotation bounds. Exact background duplicates are removed by hash, and related intervals and variants share a recorded source group. The evaluated collection incorporates revised banners and mixed overlays for 20 short backgrounds, with their clean frames, audio, and transcripts retained.
\subsection{Evaluation coverage}
\label{sec:overlay_snapshot}
Evaluating seven methods on all 200 mixed cases yields 1,400 method--case scores. The 180 short cases come from 159 source groups and the 20 long cases from 20 groups, with 178 distinct source groups across the full comparison. Section~\ref{sec:identity-controls} evaluates preservation on clean inputs separately.

\section{Evaluation protocols}
\label{sec:protocol_details}
\subsection{Public object-removal benchmarks}
\label{sec:object_metrics}
\noindent\textbf{Object inference.}
EraseAnything uses the windowing procedure in Appendix~\ref{sec:overlay_inference_details} with an instance mask and a fixed removal instruction on an aspect-preserving $1024\times576$ canvas. We restore the source dimensions, frame count and frame rate and encode with H.264 at CRF~18.

\noindent\textbf{Full-sequence scoring.}
For the unmarked rows of Table~\ref{tab:supp_fullseq}, PSNR, SSIM, LPIPS and FVD use all 90 ROSE or 240 VOR-Eval frames per clip at $832\times480$. For regional MAE, we pool absolute RGB errors over dataset pixels in each region on a $1024\times576$ canvas, using $[0,1]$ RGB values and excluding letterbox padding. The object region follows the annotation. Outside it, a maximum absolute source--target difference above 0.05 across RGB channels identifies associated effects and other paired changes. The remaining pixels form the background region.

\subsection{Overlay inputs and baseline inference}
\label{sec:supp_overlay_inputs}
\noindent\textbf{Full-video inference.}
EraseAnything retains 20 frames per 41-frame window for both duration groups. Kiwi-Instruct, Lucy-Edit, CLEAR and MiniMax-Remover retain 72 of 81 frames. Table~\ref{tab:supp_baseline_settings} lists landscape resolutions and size ceilings. EraseAnything, Kiwi, Lucy and MiniMax also use portrait and square buckets. CLEAR preserves aspect ratio, ProPainter uses flow and propagation, and DiffuEraser uses its propagation prior and 22-frame diffusion chunks. For scoring, we restore the source resolution, frame count and frame rate and store lossless FFV1 RGB.

Box-guided methods receive the union of the annotation rectangles. We score each decoded video against the same target and exact support without pasting source pixels back outside the boxes.

\begin{ablationtable}
\eaTableSetup
\caption{Mixed-overlay comparison settings. The step count refers to denoising iterations, while ProPainter uses propagation. The resolution column gives the landscape canvas or size ceiling used before restoring the source dimensions.}
\label{tab:supp_baseline_settings}
\begin{tabularx}{\eaTableWidth}{@{}l l c >{\raggedright\arraybackslash}X@{}}
\toprule
\textbf{Method} & Target input & Steps & Canvas or size ceiling\\
\midrule
Lucy-Edit 1.1~\cite{lucy11} & Instruction & 50 & $832\times480$\\
CLEAR~\cite{clear} & Subtitle instruction & 5 & $1280\times720$ area\\
Kiwi-Instruct~\cite{kiwi} & Instruction & 50 & $1280\times720$\\
MiniMax-Remover~\cite{minimax} & Box mask & 6 & $832\times480$\\
DiffuEraser~\cite{diffueraser} & Box mask & 2 & Long side 960\\
ProPainter~\cite{propainter} & Box mask & -- & Long side 1,280\\
\eaBand\textbf{EraseAnything} & Instruction & 4 & $1024\times576$\\
\bottomrule
\end{tabularx}
\end{ablationtable}

\subsection{Regional reconstruction and temporal metrics}
\label{sec:supp_overlay_metrics}

Let $\hat y_t$ and $y_t$ be the predicted and clean RGB frames in $[0,1]$, with error $e_t(p)=\hat y_t(p)-y_t(p)$ at pixel $p$. Let $S_t$ be the exact alpha-defined overlay support and $\Omega$ the image grid. Edit, Keep, and Full use $R_t=S_t$, $\Omega\setminus S_t$, and $\Omega$, respectively. With $N_R=\sum_t|R_t|$, the pooled pixel scores are
\begin{equation}
\begin{aligned}
  \mathrm{MSE}_R &= \frac{\sum_t\sum_{p\in R_t}\|e_t(p)\|_2^2}{3N_R},\\
  \mathrm{MAE}_R &= \frac{\sum_t\sum_{p\in R_t}\|e_t(p)\|_1}{3N_R},\\
  \mathrm{PSNR}_R &= -10\log_{10}\max(\mathrm{MSE}_R,10^{-10}).
\end{aligned}
\label{eq:overlay-pixel-metrics}
\end{equation}
Thus PSNR is computed from error pooled across the full clip and capped at 100~dB. Keep MAE isolates background error, while Full scores include both removal and preservation.

SSIM~\cite{ssim} compares local image structure using an $11\times11$ Gaussian window with standard deviation $1.5$. We compute the SSIM map per RGB channel and average the channels. Regional SSIM averages the map values over all sampled pixels in the region, whereas Full SSIM uses the full image grid on the same sampled frames. AlexNet LPIPS~\cite{lpips} v0.1 measures perceptual difference. For Edit LPIPS, we form $\tilde y_t=S_t\hat y_t+(1-S_t)y_t$, with $S_t$ interpreted as a binary mask, and compare $\tilde y_t$ with $y_t$ after cropping to a fixed tight bounding box enclosing the overlay support over the entire clip, expanded by 16 native pixels on each side and clipped to the image. We limit the long side of each crop to 512 pixels and apply shared clean-target boundary padding to any dimension below 64 after resizing. Full LPIPS compares whole predicted and clean frames with the same AlexNet preprocessing.

For temporal scoring, let $\mathcal T$ contain adjacent-frame transitions excluding detected clean-target scene cuts, and let $B_t=S_{t-1}\cup S_t$. We compute
\begin{equation}
  \mathrm{TDE}_{\mathrm{Edit}}=
  \sqrt{\frac{\sum_{t\in\mathcal T}\sum_{p\in B_t}
  \|e_t(p)-e_{t-1}(p)\|_2^2}
  {3\sum_{t\in\mathcal T}|B_t|}}.
\label{eq:overlay-tde}
\end{equation}
Full TDE replaces $B_t$ with $\Omega$. This score measures reconstruction of temporal changes at fixed pixel locations.

PSNR, MAE, and TDE use every frame. SSIM and LPIPS use a prediction-independent frozen schedule: the first and last frames, 2~Hz samples, and each change in visible target sprite IDs together with its two neighboring frames on either side. Edit LPIPS averages sampled frames with nonempty overlay support, while Full LPIPS averages all sampled frames within the clip. Table~\ref{tab:overlay_results} and Fig.~\ref{fig:overlay_categories} scale LPIPS, MAE, and TDE by $10^2$. Table~\ref{tab:supp_category_metrics} gives unscaled values.
Let $s_i$ be a clip score and $\mathcal I_g$ the clips from source group $g$. The reported mean is
\begin{equation}
\bar s=\frac{1}{G}\sum_{g=1}^{G}\frac{1}{|\mathcal I_g|}\sum_{i\in\mathcal I_g}s_i.
\label{eq:supp_group_mean}
\end{equation}
Consequently, related clips contribute a single group mean, and each short, long, or overall result averages the group means within that partition. 

\section{Fixed-clip throughput protocol}
\label{sec:ablation_details}

\label{sec:supp_inference_throughput}

For Table~\ref{tab:inference_throughput}, we time one $240$-frame, $832\times480$ clip per task on a single A100 80\,GB at batch size one. We use each method's native steps, precision and windows and report the median of three runs after one warm-up. Timing includes conditioning, VAE encoding and decoding, sampling, and overlapping windows. We supply any required masks in advance and exclude mask detection, model loading, and video I/O. MiniMax-Remover uses 12 object steps and six overlay steps, and DiffuEraser timing includes its propagation prior.

On the object clip, EraseAnything reaches $8.37\times$ the throughput of ROSE. On the overlay clip, it reaches $8.96\times$ the throughput of Lucy-Edit and $1.09\times$ that of ProPainter with a supplied mask.

\clearpage
\clearpage
\begin{figure*}[!tp]
\noindent\begin{minipage}[c]{.75\linewidth}
\includegraphics[width=\linewidth]{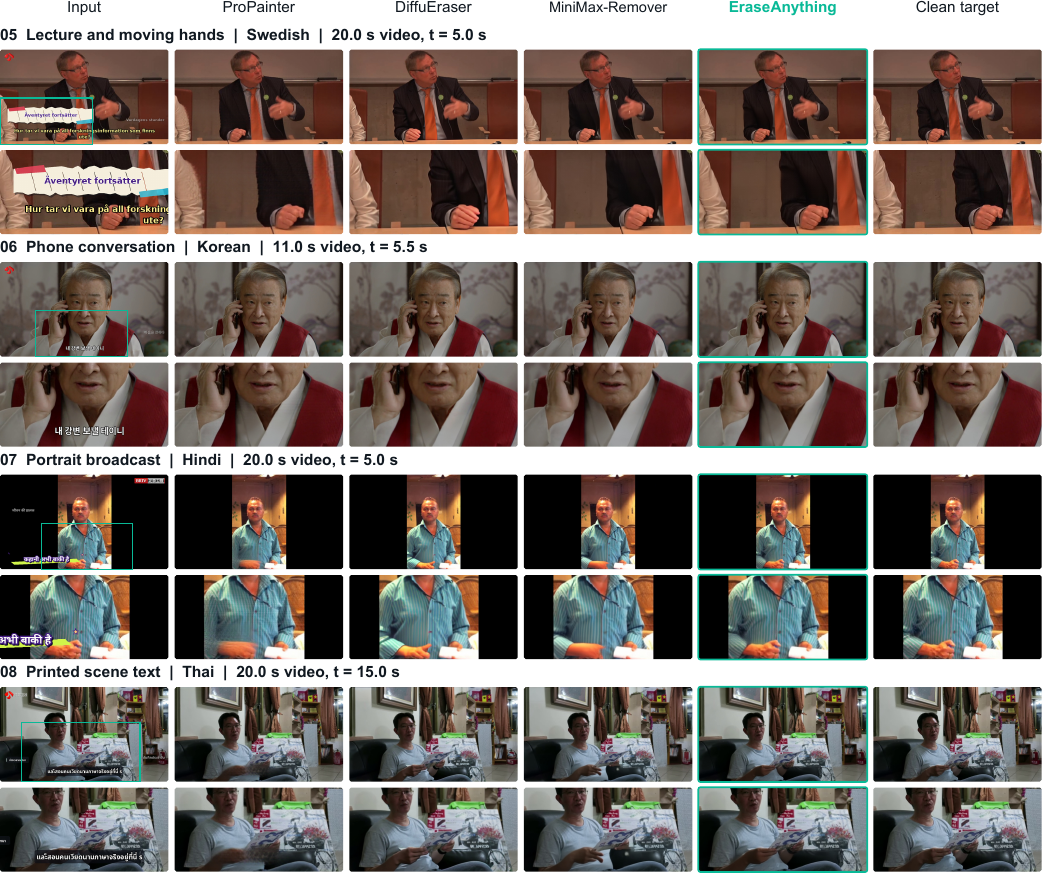}
\end{minipage}\hfill\begin{minipage}[c]{0.22\linewidth}
\captionsetup{justification=raggedright,singlelinecheck=false}
\caption{Short videos with Swedish, Korean, Hindi and Thai speech. The Thai clip contains both printed scene text and overlaid graphics. Its clean target shows which lettering should remain.}
\label{fig:supp_overlay_2}
\end{minipage}\par\vspace{7pt}
\noindent\begin{minipage}[c]{.75\linewidth}
\includegraphics[width=\linewidth]{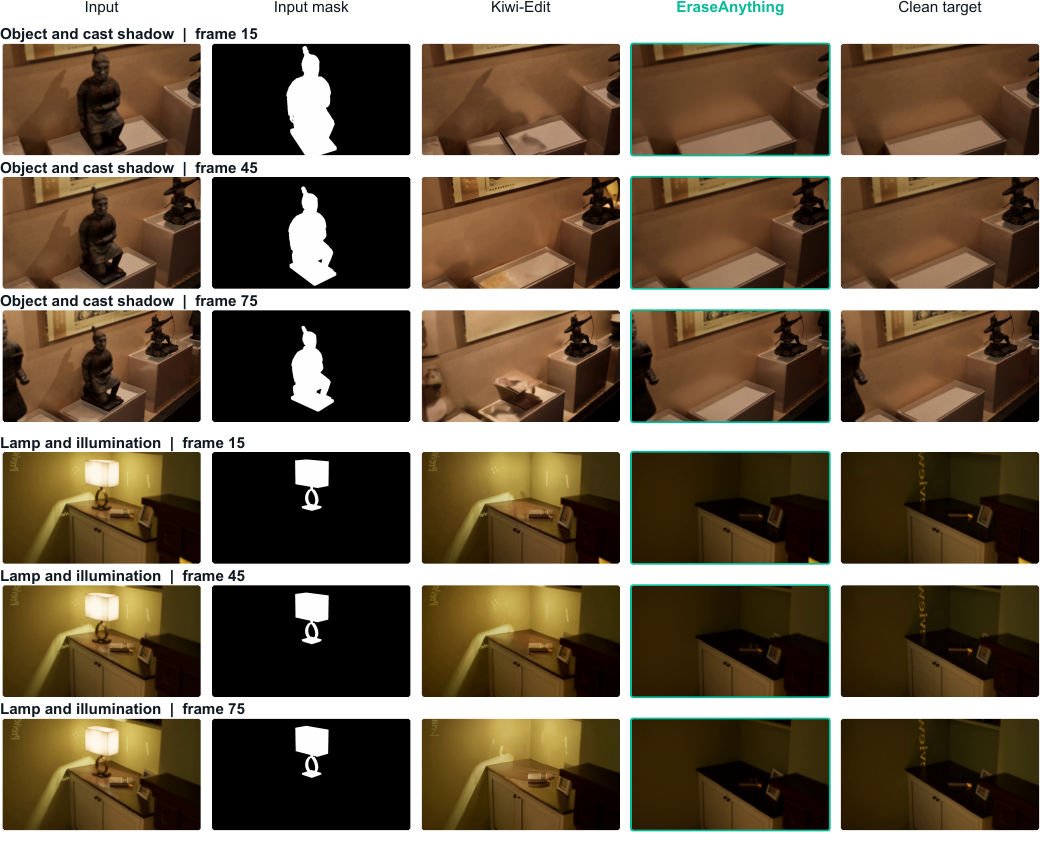}
\end{minipage}\hfill\begin{minipage}[c]{0.22\linewidth}
\captionsetup{justification=raggedright,singlelinecheck=false}
\caption{Object removal at three times in two ROSE clips. EraseAnything receives the object mask and Kiwi-Edit receives a target-specific instruction.}
\label{fig:diagnostics}
\par\smallskip\small\noindent
In the statue clip, Kiwi-Edit leaves a shadow on the wall and a remnant on the plinth in frame~75. In the lamp clip, the lamp disappears but its light remains on the wall and cabinet. EraseAnything recovers the bare plinth and the darker room shown in the clean targets, including regions outside the mask.
\end{minipage}
\end{figure*}
\begin{figure*}[!tp]
\noindent\begin{minipage}[c]{.745\linewidth}
\includegraphics[width=\linewidth]{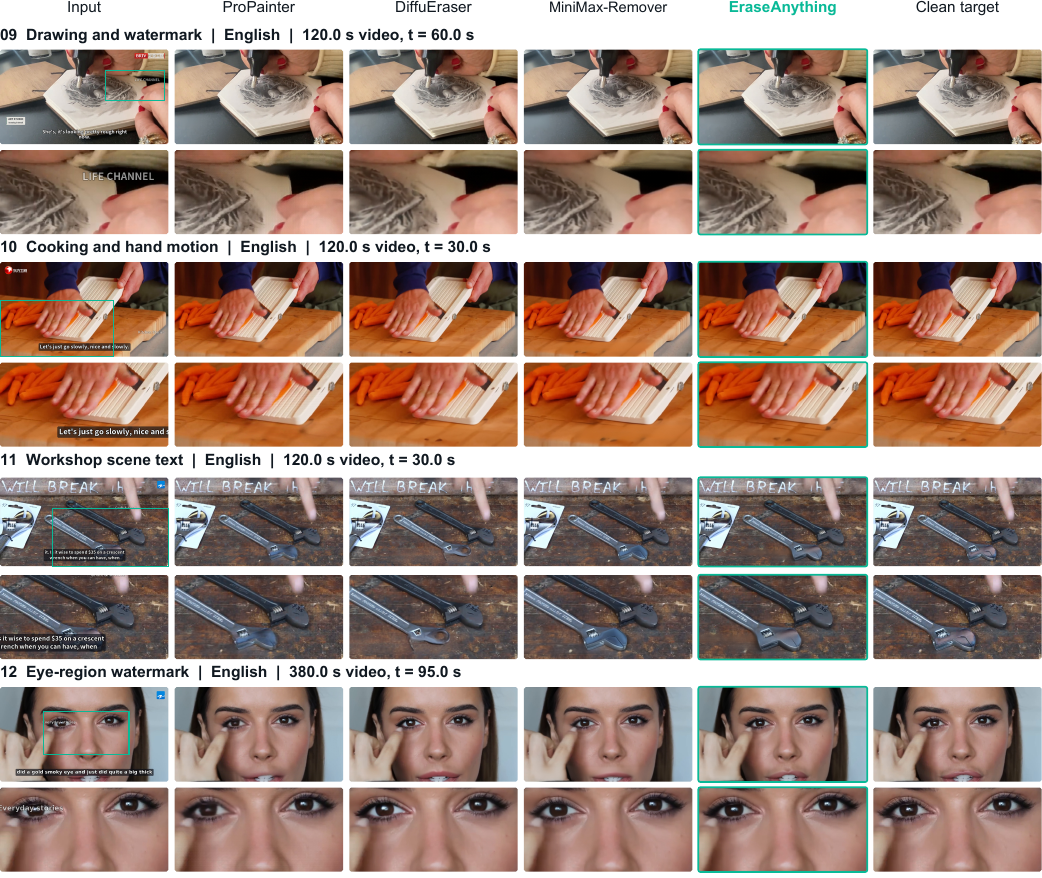}
\end{minipage}\hfill\begin{minipage}[c]{0.225\linewidth}
\captionsetup{justification=raggedright,singlelinecheck=false}
\caption{Long videos of drawing, cooking, workshop activity and makeup. Each crop shows the same region across methods.}
\label{fig:supp_overlay_3}
\par\smallskip\small\noindent
In the drawing, fine pencil strokes continue beneath the watermark. Several baselines soften these strokes. In the workshop, the subtitles cross the head of a wrench, where DiffuEraser leaves an opening in the metal. EraseAnything follows the pencil lines and the wrench outline more closely.
\end{minipage}\par\vspace{7pt}
\noindent\begin{minipage}[c]{.745\linewidth}
\includegraphics[width=\linewidth]{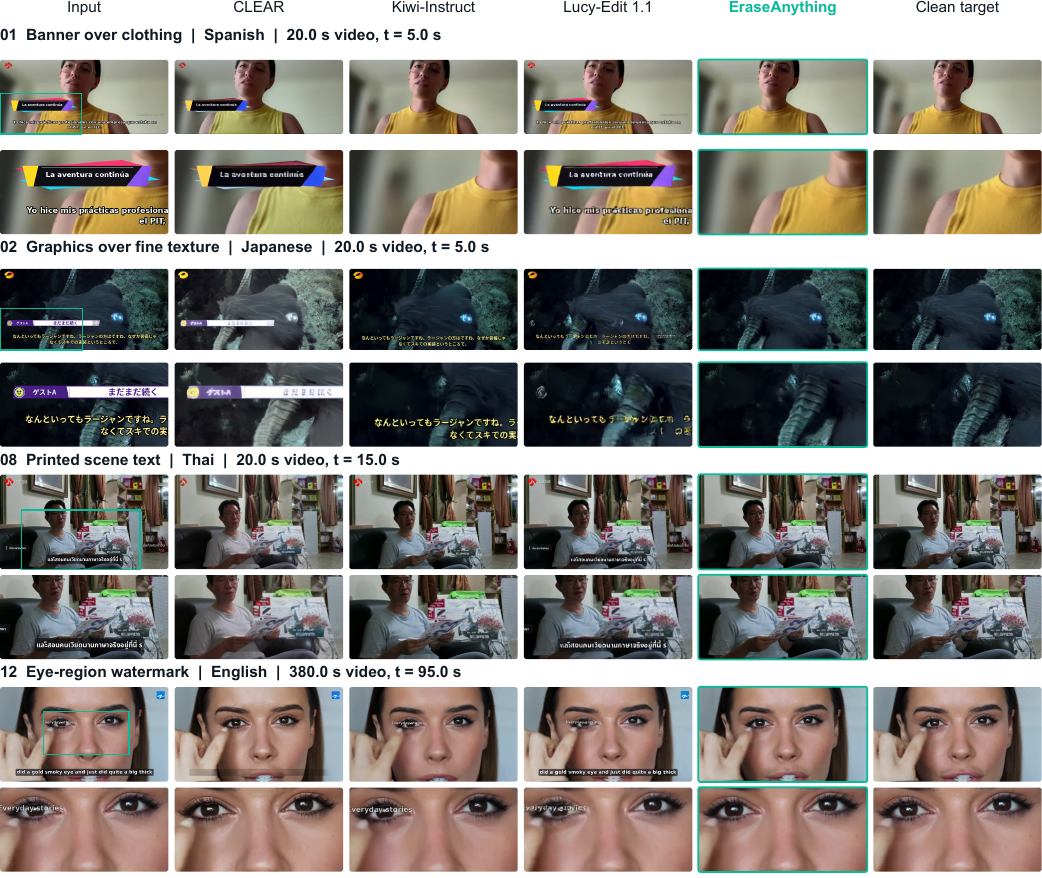}
\end{minipage}\hfill\begin{minipage}[c]{0.225\linewidth}
\captionsetup{justification=raggedright,singlelinecheck=false}
\caption{Instruction-guided removal with CLEAR, Kiwi-Instruct, Lucy-Edit~1.1 and EraseAnything on four clips.}
\label{fig:supp_instruction}
\par\smallskip\small\noindent
In the Spanish clip, CLEAR removes the subtitles but leaves the banner across the shirt. Lucy-Edit retains both. In the Japanese clip, CLEAR leaves the banner, while Kiwi-Instruct and Lucy-Edit leave subtitle text. EraseAnything clears both types of overlay in the frames shown.
\end{minipage}
\end{figure*}


\begin{thebibliography}{26}
\providecommand{\natexlab}[1]{#1}
\providecommand{\url}[1]{\texttt{#1}}
\expandafter\ifx\csname urlstyle\endcsname\relax
  \providecommand{\doi}[1]{doi: #1}\else
  \providecommand{\doi}{doi: \begingroup \urlstyle{rm}\Url}\fi

\bibitem[Bai et~al.(2025)Bai, Chen, Liu, Wang, Ge, Song, Dang, Wang, Wang,
  Tang, et~al.]{qwen25vl}
Shuai Bai, Keqin Chen, Xuejing Liu, Jialin Wang, Wenbin Ge, Sibo Song, Kai
  Dang, Peng Wang, Shijie Wang, Jun Tang, et~al.
\newblock {Qwen2.5-VL} technical report.
\newblock \emph{arXiv preprint arXiv:2502.13923}, 2025.

\bibitem[Carion et~al.(2026)Carion, Gustafson, Hu, Debnath, Hu, Suris
  Coll-Vinent, Ryali, Alwala, Khedr, Huang, et~al.]{sam3}
Nicolas Carion, Laura Gustafson, Yuan-Ting Hu, Shoubhik Debnath, Ronghang Hu,
  Didac Suris Coll-Vinent, Chaitanya Ryali, Kalyan~Vasudev Alwala, Haitham
  Khedr, Andrew Huang, et~al.
\newblock {SAM 3}: Segment anything with concepts.
\newblock In \emph{ICLR}, 2026.

\bibitem[{Decart AI Team}(2025)]{lucy11}
{Decart AI Team}.
\newblock {Lucy Edit}: Open-weight text-guided video editing.
\newblock Technical report, Decart AI, 2025.

\bibitem[Fu et~al.(2026)Fu, Zheng, Dai, and Ding]{effecterase}
Yang Fu, Yike Zheng, Ziyun Dai, and Henghui Ding.
\newblock {EffectErase}: Joint video object removal and insertion for
  high-quality effect erasing.
\newblock In \emph{CVPR}, 2026.

\bibitem[He et~al.(2026)He, Wang, Tang, Yang, and Hu]{clear}
Qingdong He, Chaoyi Wang, Peng Tang, Yifan Yang, and Xiaobin Hu.
\newblock {CLEAR}: Context-aware learning with end-to-end mask-free inference
  for adaptive video subtitle removal.
\newblock In \emph{ICML}, pages 41961--41974. PMLR, 2026.

\bibitem[Hu et~al.(2026)Hu, Chen, Li, Wang, Wang, Zhou, and Luan]{svor}
Jiagao Hu, Yuxuan Chen, Fuhao Li, Zepeng Wang, Fei Wang, Daiguo Zhou, and Jian
  Luan.
\newblock From ideal to real: Stable video object removal under imperfect
  conditions.
\newblock \emph{arXiv preprint arXiv:2603.09283}, 2026.

\bibitem[Hui and Bai(2026)]{sedit}
Zheng Hui and Yunlong Bai.
\newblock {SEDiT}: Mask-free video subtitle erasure via one-step diffusion
  transformer.
\newblock \emph{arXiv preprint arXiv:2605.14894}, 2026.

\bibitem[Jiang et~al.(2025)Jiang, Han, Mao, Zhang, Pan, and Liu]{vace}
Zeyinzi Jiang, Zhen Han, Chaojie Mao, Jingfeng Zhang, Yulin Pan, and Yu Liu.
\newblock {VACE}: All-in-one video creation and editing.
\newblock In \emph{ICCV}, pages 17191--17202, 2025.

\bibitem[Kumari et~al.(2026)Kumari, Wang, Zhao, Nitzan, Li, Singh, Zhang,
  Shechtman, Zhu, and Huang]{npedit}
Nupur Kumari, Sheng-Yu Wang, Cherry Zhao, Yotam Nitzan, Yuheng Li,
  Krishna~Kumar Singh, Richard Zhang, Eli Shechtman, Jun-Yan Zhu, and Xun
  Huang.
\newblock Learning an image editing model without image editing pairs.
\newblock In \emph{ICLR}, pages 111234--111265, 2026.

\bibitem[Li et~al.(2025{\natexlab{a}})Li, Xu, Zhan, Mu, Li, Cheng, Chen, Chen,
  Ye, Wang, et~al.]{openhumanvid}
Hui Li, Mingwang Xu, Yun Zhan, Shan Mu, Jiaye Li, Kaihui Cheng, Yuxuan Chen,
  Tan Chen, Mao Ye, Jingdong Wang, et~al.
\newblock {OpenHumanVid}: A large-scale high-quality dataset for enhancing
  human-centric video generation.
\newblock In \emph{CVPR}, pages 7752--7762, 2025{\natexlab{a}}.

\bibitem[Li et~al.(2025{\natexlab{b}})Li, Xue, Ren, and Bo]{diffueraser}
Xiaowen Li, Haolan Xue, Peiran Ren, and Liefeng Bo.
\newblock {DiffuEraser}: A diffusion model for video inpainting.
\newblock \emph{arXiv preprint arXiv:2501.10018}, 2025{\natexlab{b}}.

\bibitem[Lin et~al.(2026)Lin, Liang, Zeng, Bai, Chen, and Shou]{kiwi}
Yiqi Lin, Guoqiang Liang, Ziyun Zeng, Zechen Bai, Yanzhe Chen, and Mike~Zheng
  Shou.
\newblock {Kiwi-Edit}: Versatile video editing via instruction and reference
  guidance.
\newblock \emph{arXiv preprint arXiv:2603.02175}, 2026.

\bibitem[Lipman et~al.(2023)Lipman, Chen, Ben-Hamu, Nickel, and
  Le]{flowmatching}
Yaron Lipman, Ricky T.~Q. Chen, Heli Ben-Hamu, Maximilian Nickel, and Matt Le.
\newblock Flow matching for generative modeling.
\newblock In \emph{ICLR}, 2023.

\bibitem[Loshchilov and Hutter(2019)]{adamw}
Ilya Loshchilov and Frank Hutter.
\newblock Decoupled weight decay regularization.
\newblock In \emph{ICLR}, 2019.

\bibitem[Miao et~al.(2025)Miao, Feng, Zeng, Gao, Liu, Yan, Qi, Chen, Wang, and
  Zhao]{rose}
Chenxuan Miao, Yutong Feng, Jianshu Zeng, Zixiang Gao, Hantang Liu, Yunfeng
  Yan, Donglian Qi, Xi Chen, Bin Wang, and Hengshuang Zhao.
\newblock {ROSE}: Remove objects with side effects in videos.
\newblock In \emph{NeurIPS}, pages 149140--149162, 2025.

\bibitem[Miao et~al.(2026)Miao, Ma, Jia, Gao, Zhang, Jiao, and Li]{deoverlay}
Deshui Miao, Yuhang Ma, Shaoyong Jia, Wenzhao Gao, Yue Zhang, Shaohui Jiao, and
  Xin Li.
\newblock {DeOverlay}: A benchmark and source-anchored flow for video overlay
  removal.
\newblock \emph{arXiv preprint arXiv:2610.26081}, 2026.

\bibitem[Radford et~al.(2023)Radford, Kim, Xu, Brockman, McLeavey, and
  Sutskever]{whisper}
Alec Radford, Jong~Wook Kim, Tao Xu, Greg Brockman, Christine McLeavey, and
  Ilya Sutskever.
\newblock Robust speech recognition via large-scale weak supervision.
\newblock In \emph{ICML}, pages 28492--28518. PMLR, 2023.

\bibitem[Tan et~al.(2024)Tan, Qian, Chen, Yang, Chen, and Li]{e2ed}
Zhiyu Tan, WenXu Qian, Hesen Chen, Mengping Yang, Lei Chen, and Hao Li.
\newblock {E2ED}$^{2}$: Direct mapping from noise to data for enhanced
  diffusion models.
\newblock \emph{arXiv preprint arXiv:2412.21044}, 2024.

\bibitem[Tao et~al.(2026)Tao, Zheng, Xu, Du, Shao, Wang, Chen, Jin, Zhu, Yu,
  et~al.]{lvomnibench}
Keda Tao, Yuhua Zheng, Jia Xu, Wenjie Du, Kele Shao, Hesong Wang, Xueyi Chen,
  Xin Jin, Junhan Zhu, Bohan Yu, et~al.
\newblock {LVOmniBench}: Pioneering long audio-video understanding evaluation
  for omnimodal {LLMs}.
\newblock \emph{arXiv preprint arXiv:2603.19217}, 2026.

\bibitem[Unterthiner et~al.(2019)Unterthiner, van Steenkiste, Kurach, Marinier,
  Michalski, and Gelly]{fvd}
Thomas Unterthiner, Sjoerd van Steenkiste, Karol Kurach, Rapha{\"e}l Marinier,
  Marcin Michalski, and Sylvain Gelly.
\newblock {FVD}: A new metric for video generation.
\newblock In \emph{ICLR Workshops}, 2019.

\bibitem[Wang et~al.(2004)Wang, Bovik, Sheikh, and Simoncelli]{ssim}
Zhou Wang, Alan~Conrad Bovik, Hamid~Rahim Sheikh, and Eero~P. Simoncelli.
\newblock Image quality assessment: From error visibility to structural
  similarity.
\newblock \emph{IEEE TIP}, 13\penalty0 (4):\penalty0 600--612, 2004.

\bibitem[Yu et~al.(2025)Yu, Zeng, Zheng, and Luo]{omnipaint}
Yongsheng Yu, Ziyun Zeng, Haitian Zheng, and Jiebo Luo.
\newblock {OmniPaint}: Mastering object-oriented editing via disentangled
  insertion-removal inpainting.
\newblock In \emph{ICCV}, pages 17324--17334, 2025.

\bibitem[Zhang et~al.(2018)Zhang, Isola, Efros, Shechtman, and Wang]{lpips}
Richard Zhang, Phillip Isola, Alexei~A. Efros, Eli Shechtman, and Oliver Wang.
\newblock The unreasonable effectiveness of deep features as a perceptual
  metric.
\newblock In \emph{CVPR}, pages 586--595, 2018.

\bibitem[Zhao et~al.(2026)Zhao, Wang, Yang, and Zhou]{objectclear}
Jixin Zhao, Zhouxia Wang, Peiqing Yang, and Shangchen Zhou.
\newblock Precise object and effect removal with adaptive target-aware
  attention.
\newblock In \emph{CVPR}, pages 19370--19379, 2026.

\bibitem[Zhou et~al.(2023)Zhou, Li, Chan, and Loy]{propainter}
Shangchen Zhou, Chongyi Li, Kelvin C.~K. Chan, and Chen~Change Loy.
\newblock {ProPainter}: Improving propagation and transformer for video
  inpainting.
\newblock In \emph{ICCV}, pages 10477--10486, 2023.

\bibitem[Zi et~al.(2025)Zi, Peng, Qi, Wang, Zhao, Xiao, and Wong]{minimax}
Bojia Zi, Weixuan Peng, Xianbiao Qi, Jianan Wang, Shihao Zhao, Rong Xiao, and
  Kam-Fai Wong.
\newblock {MiniMax-Remover}: Taming bad noise helps video object removal.
\newblock In \emph{NeurIPS}, pages 75518--75547, 2025.

\end{thebibliography}
\end{document}